\documentclass[pdflatex,sn-mathphys-num]{sn-jnl}

\usepackage{graphicx}
\usepackage{multirow}
\usepackage{amsmath,amssymb,amsfonts}
\usepackage{amsthm}
\usepackage{mathrsfs}
\usepackage[title]{appendix}
\usepackage{xcolor}
\usepackage{textcomp}
\usepackage{manyfoot}
\usepackage{booktabs}
\usepackage{url}
\usepackage{algorithmicx}
\usepackage{algpseudocode}
\usepackage{listings}
\usepackage{placeins}
\usepackage{hyperref}
\usepackage{url}
\begin{document}

\title[Rectal MRI foundation model]{A multi-sequence MRI foundation model for rectal cancer assessment}

\author[1,2,3,4]{\fnm{Jia} \sur{Yu}}
\equalcont{These authors contributed equally to this work.}

\author[1,2]{\fnm{Qiong} \sur{Ma}}
\equalcont{These authors contributed equally to this work.}

\author[5]{\fnm{Liheng} \sur{Liu}}
\equalcont{These authors contributed equally to this work.}

\author[6]{\fnm{Danqi} \sur{Sun}}

\author[7]{\fnm{Jie} \sur{Yuan}}

\author[8]{\fnm{Jihong} \sur{Sun}}

\author[9]{\fnm{Fu} \sur{Shen}}

\author[10]{\fnm{Feng} \sur{Feng}}

\author[1,2]{\fnm{Tingdan} \sur{Hu}}

\author[1,2]{\fnm{Dandan} \sur{Li}}

\author[1,2]{\fnm{Ruiting} \sur{Li}}

\author[1,2]{\fnm{Rui} \sur{Chen}}

\author*[1,2]{\fnm{Yiqun} \sur{Sun}}
\email{s12211230032@126.com}

\author*[3,4,11]{\fnm{Shuo} \sur{Wang}}
\email{shuowang@fudan.edu.cn}

\author*[1,2]{\fnm{Tong} \sur{Tong}}
\email{t983352@126.com}

% -------------------------
% Affiliations
% -------------------------

\affil[1]{%
  \orgdiv{Department of Radiology},
  \orgname{Fudan University Shanghai Cancer Center},
  \orgaddress{\city{Shanghai}, \postcode{200032}, \country{China}}}

\affil[2]{%
  \orgdiv{Department of Oncology},
  \orgname{Shanghai Medical College, Fudan University},
  \orgaddress{\city{Shanghai}, \postcode{200032}, \country{China}}}

\affil[3]{%
  \orgname{Digital Medical Research Center, School of Basic Medical Sciences, Fudan University},
  \orgaddress{\city{Shanghai}, \country{China}}}

\affil[4]{%
  \orgname{Shanghai Key Laboratory of MICCAI},
  \orgaddress{\city{Shanghai}, \country{China}}}

\affil[5]{%
  \orgdiv{Department of Radiology},
  \orgname{Zhongshan Hospital, Fudan University},
  \orgaddress{\city{Shanghai}, \postcode{200032}, \country{China}}}

\affil[6]{%
  \orgdiv{Department of Radiology},
  \orgname{First Affiliated Hospital of Soochow University},
  \orgaddress{\city{Suzhou}, \postcode{215006}, \country{China}}}

\affil[7]{%
  \orgdiv{Department of Radiology},
  \orgname{Shuguang Hospital Affiliated to Shanghai University of Traditional Chinese Medicine},
  \orgaddress{\city{Shanghai}, \postcode{201203}, \country{China}}}

\affil[8]{%
  \orgdiv{Department of Radiology},
  \orgname{Sir Run Run Shaw Hospital, Zhejiang University School of Medicine},
  \orgaddress{\city{Hangzhou}, \postcode{310016}, \country{China}}}

\affil[9]{%
  \orgdiv{Department of Radiology},
  \orgname{Changhai Hospital, The Navy Medical University},
  \orgaddress{\city{Shanghai}, \postcode{200433}, \country{China}}}

\affil[10]{%
  \orgdiv{Department of Radiology},
  \orgname{Nantong Tumor Hospital, Nantong University},
  \orgaddress{\city{Nantong}, \postcode{226361}, \country{China}}}

\affil[11]{%
  \orgname{Data Science Institute, Imperial College London},
  \orgaddress{\city{London}, \country{UK}}}

\abstract{
Rectal magnetic resonance imaging (MRI) guides rectal cancer management, yet qualitative interpretation suffers from inter-observer variability, while existing models remain task-specific or lack staging specificity. Here we present \textbf{RectalFM}, a disease-focused vision--language foundation model pretrained on 21,626 routine rectal MRI examinations and reports using hierarchical multi-sequence aggregation, multimodal supervision and random sequence dropout. Across 1,646 patients spanning internal, six external and prospective cohorts, frozen RectalFM outperformed generalist foundation models and fine-tuned vision transformers on 13 tumour-characterization tasks, achieving macro-averaged AUROCs of 0.775 internally, 0.713 externally and 0.804 prospectively. The same representations improved post-treatment complete response prediction alongside clinical covariates (AUROC, 0.740), enabled recurrence-risk stratification from pretreatment MRI and increased mean pathological staging accuracy across six radiologists from 75.1\% to 82.5\%. With 5\% of training labels, frozen RectalFM outperformed all full-data comparators in mean classification AUROC, while sequence dropout reduced AUROC loss from isolated absence of diffusion-weighted imaging by 75.6\%. Together, these findings establish disease-focused pretraining on routine clinical archives as a practical path towards generalizable medical imaging AI.
}


\maketitle

\section{Introduction}\label{sec:introduction}

Modern rectal cancer management requires accurate disease assessment to support risk stratification and select the most appropriate treatment strategy~\cite{hofheinz2025localised}. Rectal magnetic resonance imaging (MRI) is central to this assessment by delineating local tumour extent and identifying established high-risk features that inform prognosis and treatment planning~\cite{taylor2014mercury,patel2011mercury}. However, qualitative MRI interpretation relies heavily on radiologist expertise and suffers from substantial inter-observer variability~\cite{beets2018magnetic}, leading to inconsistent risk stratification and potentially inappropriate treatment. These limitations have motivated computational efforts to extract objective, quantitative signals from routine MRI to more reliably characterize disease extent and predict clinical outcomes.

Radiomics has sought to quantify rectal MRI by linking handcrafted tumour descriptors to clinical endpoints~\cite{horvat2018radiomics}, yet such predefined features rarely capture the full spectrum of clinically relevant imaging patterns and typically require labour-intensive manual delineation~\cite{hosny2018artificial}. Deep learning mitigates these constraints by learning predictive features directly from MRI scans for tasks such as local staging, treatment response prediction and prognostication~\cite{jiang2023rectal_mri}. Nevertheless, conventional deep learning models are largely developed as endpoint-specific silos reliant on dedicated, manually curated cohorts. Training isolated models for each clinical objective limits generalizability and incurs substantial annotation and computational overhead, underscoring the need for unified, transferable representations learned from routine clinical data.

Medical imaging foundation models address this challenge by learning reusable representations through large-scale pretraining, enabling a single backbone to adapt to diverse downstream tasks with limited labels. Recent generalist models trained across broad anatomical sites and imaging modalities have demonstrated the promise of this paradigm, supporting versatile cross-organ transfer~\cite{qiu2026mars,wang2026mmkdclip,blankemeier2026merlin}. However, such breadth often comes at the expense of clinical specificity, with generalist backbones frequently underperforming on specialized tasks~\cite{mulliqi2026comparative,zhang2024challenges}. Because pan-organ pretraining prioritizes coarse anatomical distinctions, the resulting representations often overlook the subtle, disease-specific phenotypes required to guide oncological management. This trade-off motivates disease-focused foundation models that retain multi-task adaptability while capturing fine-grained, disease-specific imaging phenotypes within a dedicated clinical domain.

Although domain-specific pretraining on routine clinical scans and radiology reports has recently outperformed generalist models in neuroimaging and renal oncology~\cite{kondepudi2026health,tao2026renalclip}, extending this paradigm to rectal MRI poses distinct challenges. Characterizing rectal tumours requires integrating three-dimensional spatial context across complementary MRI sequences while remaining robust to the incomplete sequence protocols common in routine practice. Moreover, because single-disease cohorts are inherently smaller than pan-organ repositories~\cite{zhang2024challenges}, pretraining must extract maximal supervisory signal from each examination. Routine radiology reports naturally support this goal: they distil multi-sequence findings into both structured staging categories and free-text spatial descriptions of rectal anatomy, providing complementary levels of clinical supervision that can be coupled with intrinsic visual features for data-efficient pretraining.

Here, we introduce \textbf{RectalFM}, a disease-focused vision--language foundation model pretrained on 21,626 routine rectal MRI examinations paired with radiology reports. RectalFM hierarchically aggregates spatial context across slices and sequences into a unified examination-level representation, combining random sequence dropout with joint optimization of structured report supervision, image--report contrastive alignment and slice-level visual self-supervision. We evaluate the frozen RectalFM encoder using lightweight task-specific heads across 1,646 patients spanning an internal cohort ($n=1,121$), six external cohorts ($n=417$) and a prospective cohort ($n=108$). Across 13 clinical characterization tasks, RectalFM outperforms both generalist medical foundation models and fully fine-tuned vision transformers, and its learned representations further support neoadjuvant chemoradiotherapy response prediction and survival risk stratification. Notably, with only 5\% of downstream training labels, RectalFM achieves a higher mean classification AUROC than comparator models trained with 100\% of the labelled data.

\section{Results}\label{sec:results}

\begin{figure}[!htbp]
    \centering
    \includegraphics[width=\linewidth]{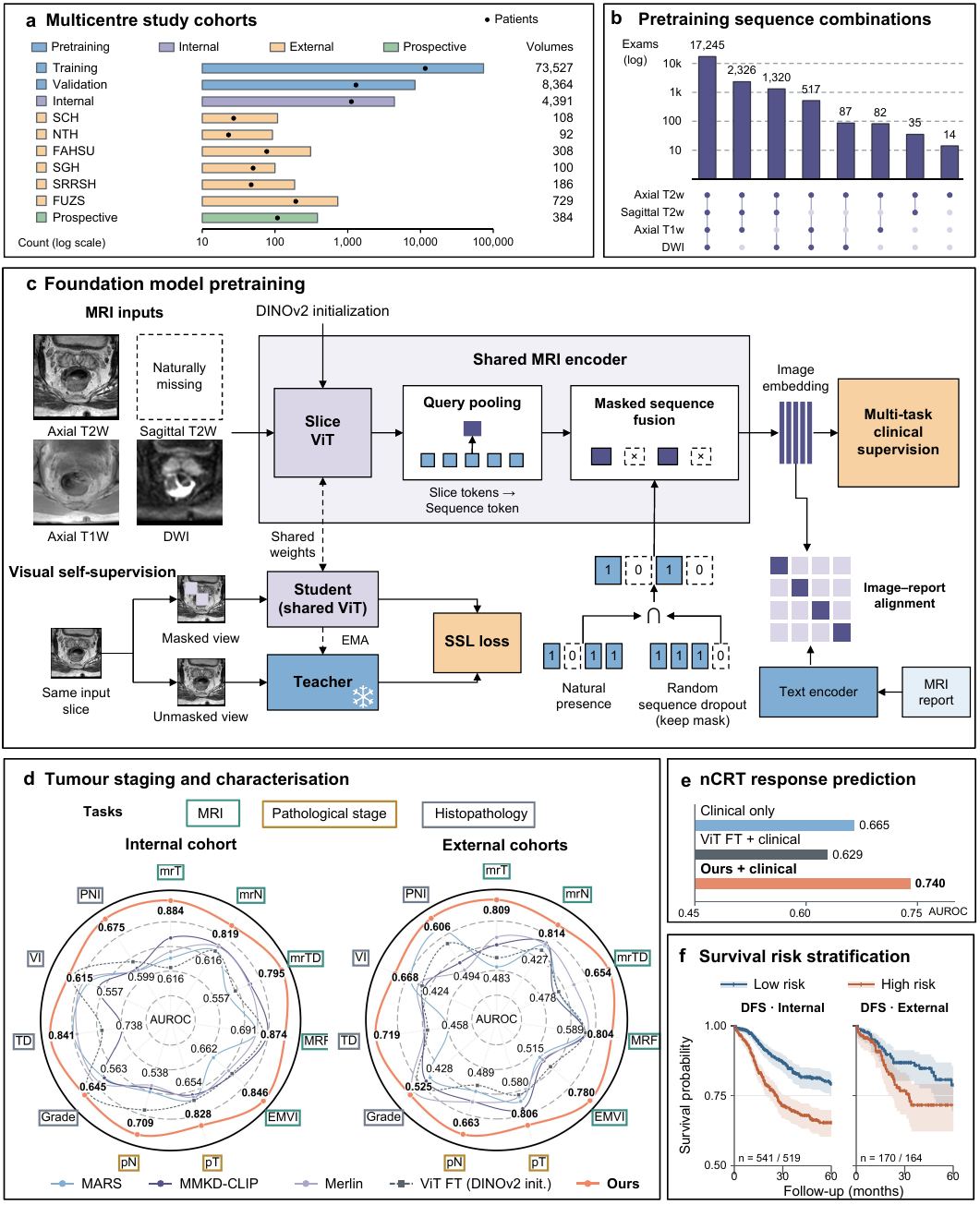}
    \caption{\textbf{Overview of the RectalFM framework and clinical evaluation.}
    \textbf{a}, Cohorts for pretraining, internal evaluation, testing across six external centres and prospective evaluation.
    \textbf{b}, Sequence availability across 21,626 pretraining examinations.
    \textbf{c}, Hierarchical architecture combining structured report supervision, image--report alignment, visual self-supervision and random sequence dropout.
    \textbf{d}, Five-fold mean AUROC across 11 classification endpoints.
    \textbf{e}, nCRT pCR discrimination.
    \textbf{f}, Internal (left) and external (right) DFS, stratified by training-median Cox risk. External centres: SCH, Shanghai Changhai Hospital; NTH, Nantong Tumor Hospital; FAHSU, the First Affiliated Hospital of Soochow University; SGH, Shuguang Hospital Affiliated to Shanghai University of Traditional Chinese Medicine; SRRSH, Sir Run Run Shaw Hospital; FUZS, Fudan University Zhongshan Hospital.}
    \label{fig:main_overview_short}
\end{figure}

To assess whether disease-focused multimodal pretraining yields a transferable imaging backbone for rectal cancer, we developed RectalFM from routine clinical MRI archives and evaluated the frozen encoder across retrospective internal, multicentre external and prospective cohorts (Fig.~\ref{fig:main_overview_short}). Below, we first describe the pretraining repository, hierarchical architecture and benchmark design (Section~\ref{sec:results_overview}), followed by detailed evaluations of multicentre tumour staging and characterization (Section~\ref{sec:results_characterization}), prospective generalization (Section~\ref{sec:results_prospective_reader}), and neoadjuvant chemoradiotherapy response prediction and survival risk stratification (Section~\ref{sec:results_outcomes}). Finally, we examine intrinsic representation geometry and label efficiency (Section~\ref{sec:results_label_efficiency}), as well as robustness to incomplete MRI protocols and the contributions of individual pretraining objectives (Section~\ref{sec:results_robustness_ablation}).

\subsection{Development and evaluation of the rectal MRI foundation model}
\label{sec:results_overview}

To capture the anatomical and acquisition variability of routine clinical imaging, we assembled a pretraining repository of 21,626 rectal MRI examinations from 12,906 patients, partitioned at the patient level into training ($n=11,610$) and validation ($n=1,296$) splits (Fig.~\ref{fig:main_overview_short}a). Reflecting routine clinical workflows, axial T2-weighted imaging was universally available, whereas 79.7\% of examinations contained the full four-sequence protocol (axial and sagittal T2-weighted, axial T1-weighted and diffusion-weighted imaging (DWI)) and 20.3\% lacked one or more ancillary sequences (Fig.~\ref{fig:main_overview_short}b). Downstream evaluation spanned 1,646 non-overlapping patients across an internal cohort ($n=1,121$), six external cohorts ($n=417$) and a prospective cohort ($n=108$; Fig.~\ref{fig:main_overview_short}a).

To accommodate variable slice stacks and incomplete protocols, RectalFM employs a three-stage hierarchical encoder that maps multi-sequence examinations into a unified embedding (Fig.~\ref{fig:main_overview_short}c). A shared DINOv2-initialized vision transformer encodes individual slices~\cite{oquab2024dinov2}, learned-query pooling aggregates variable-length slice stacks into sequence representations, and masked cross-sequence attention fuses available modalities. During pretraining, the encoder was jointly optimized with structured report supervision, image--report contrastive alignment and slice-level visual self-supervision, while random sequence dropout trained the model to tolerate missing ancillary sequences.

We then froze the pretrained RectalFM image encoder and fitted lightweight task-specific heads across three stages of the rectal cancer care pathway: 13 tumour-characterization tasks (11 classification and two continuous anatomical regression endpoints), neoadjuvant chemoradiotherapy (nCRT) pathological complete response (pCR) prediction and survival risk stratification. Across internal and multicentre external evaluations, frozen RectalFM outperformed three frozen generalist medical foundation models (MARS~\cite{qiu2026mars}, MMKD-CLIP~\cite{wang2026mmkdclip} and Merlin~\cite{blankemeier2026merlin}) and an end-to-end fine-tuned DINOv2 vision transformer (ViT FT) on tumour characterization (Fig.~\ref{fig:main_overview_short}d), improved post-nCRT pCR discrimination over clinical-only and multimodal ViT FT baselines (Fig.~\ref{fig:main_overview_short}e), and supported disease-free survival (DFS) risk stratification from baseline MRI (Fig.~\ref{fig:main_overview_short}f).

\begin{figure}[!htbp]
    \centering
    \includegraphics[width=\linewidth]{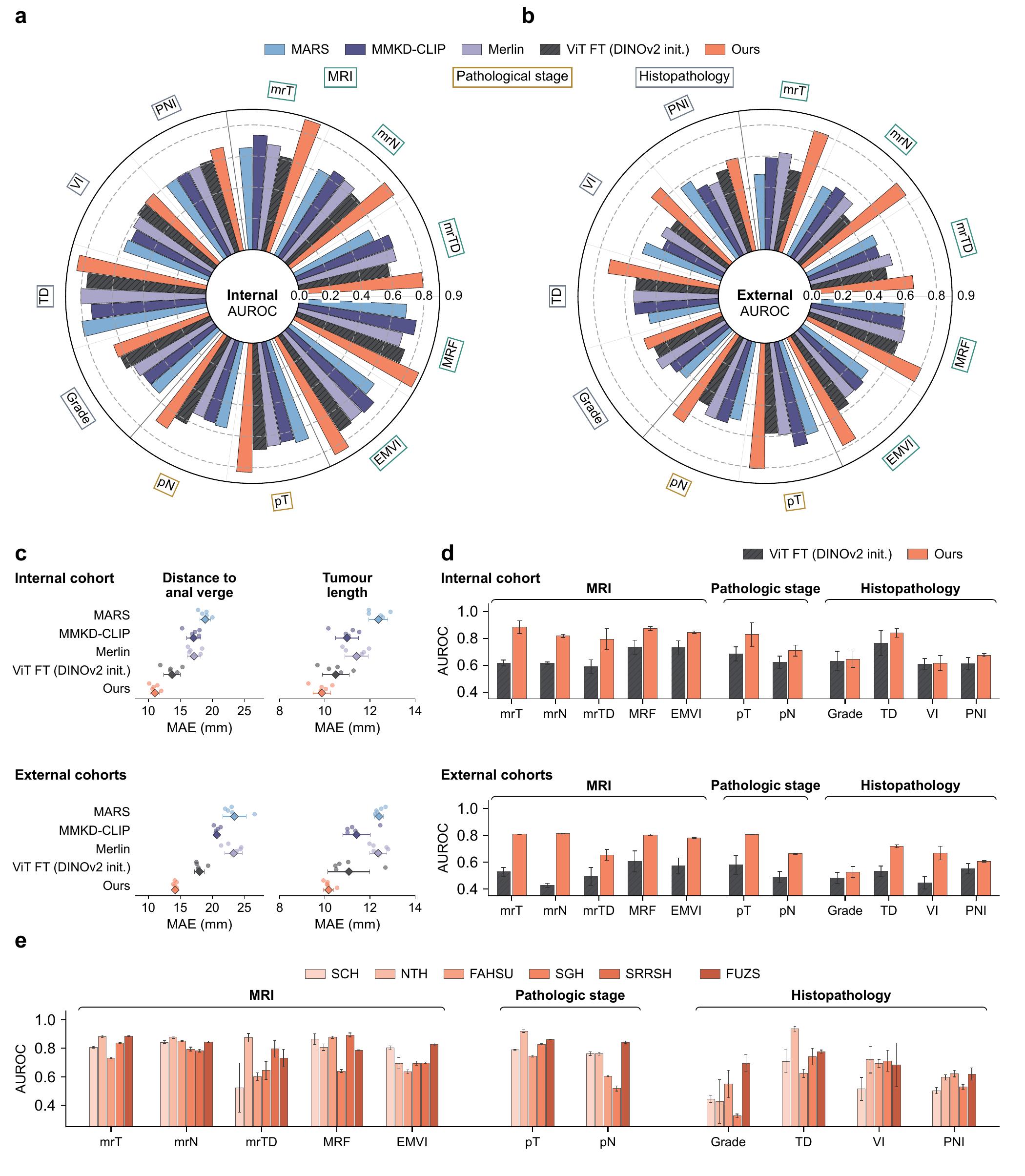}
    \caption{\textbf{Multicentre tumour staging and characterization.}
    \textbf{a},\textbf{b}, Five-fold mean AUROC across 11 classification tasks in the internal (\textbf{a}; $n=1,121$ MRI; $n=464$ pathology, $n=243$ tumour deposits) and external (\textbf{b}; $n=417$ MRI; $n=212$ pathology) cohorts.
    \textbf{c}, Regression MAE for anal-verge distance ($n=1,116/415$) and tumour length ($n=1,118/367$). Circles indicate individual fold models; diamonds indicate the five-model mean.
    \textbf{d}, Task-specific AUROC comparison between RectalFM (Ours) and ViT FT.
    \textbf{e}, RectalFM AUROC across six external centres. FUZS includes 193 patients for MRI tasks and 35 with eligible pathological labels. Error bars in \textbf{c}--\textbf{e} indicate mean $\pm$ s.d. ($n=5$ models).}
    \label{fig:fig2_concise}
\end{figure}

\subsection{Multicentre evaluation of tumour staging and characterization}
\label{sec:results_characterization}

Preoperative MRI guides rectal cancer management by stratifying local invasion depth, surgical margin risk and nodal dissemination. Across all 11 classification endpoints in the internal ($n=1,121$) and multicentre external ($n=417$) cohorts, the frozen RectalFM encoder ranked first on every task, achieving macro-averaged areas under the receiver operating characteristic curve (AUROCs) of 0.775 internally and 0.713 externally (Fig.~\ref{fig:fig2_concise}a,b; Supplementary Table~4). By contrast, comparator models degraded markedly under external distribution shift: ViT FT dropped from 0.656 internally to 0.519 externally, and generalist foundation models (MARS, MMKD-CLIP and Merlin) dropped from 0.633--0.655 to 0.520--0.545. Overall, RectalFM significantly outperformed ViT FT in seven of the 11 tasks internally and nine of 11 externally.

On radiological endpoints that directly inform surgical planning and local recurrence risk, RectalFM maintained strong and centre-consistent discrimination. Internal and external AUROCs exceeded 0.78 across all core staging markers, including T3--4 versus T1--2 stage (0.884 [95\% CI, 0.857--0.908] internally and 0.809 [95\% CI, 0.752--0.861] externally), mesorectal fascia (MRF) involvement (0.874 and 0.804), extramural vascular invasion (EMVI; 0.846 and 0.780) and nodal involvement (0.819 and 0.814), with lower external transfer for MRI-detected tumour deposits (0.795 and 0.654; Supplementary Table~4). Paired patient-bootstrap comparisons confirmed significant gains over ViT FT across all five radiological endpoints in both cohorts (Fig.~\ref{fig:fig2_concise}d), and performance remained stable across individual external centres (for example, nodal AUROCs of 0.784--0.877; Fig.~\ref{fig:fig2_concise}e).

\begin{figure}[!htbp]
    \centering
    \includegraphics[width=\linewidth]{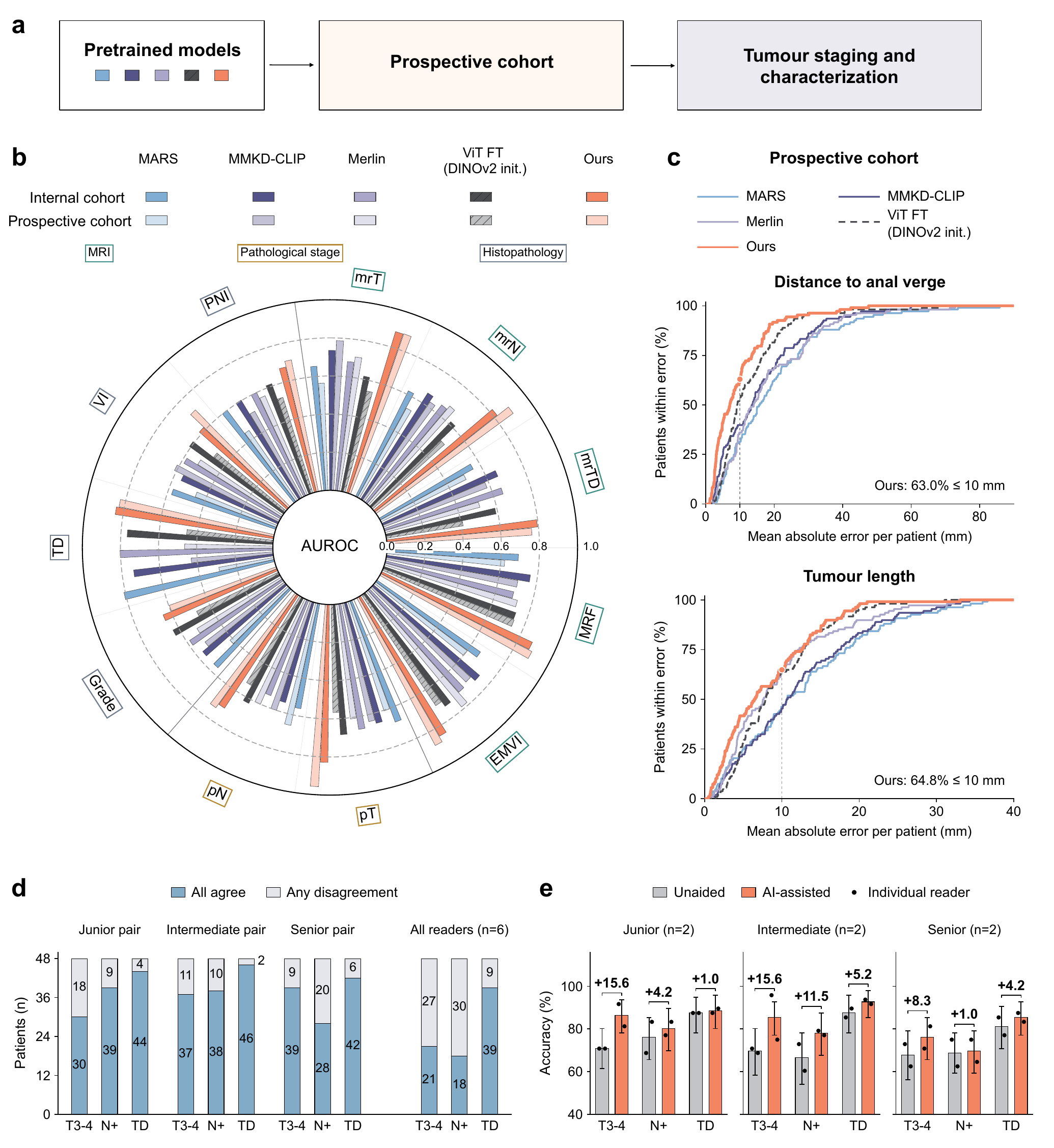}
    \caption{\textbf{Prospective validation of locked RectalFM models.}
    \textbf{a}, Prospective cohort design ($n=108$; 48 upfront surgery, 60 nCRT).
    \textbf{b}, Five-model mean AUROC across internal and prospective cohorts ($n=108$ for MRI tasks; $n=48$ for pathology, $n=47$ for grade).
    \textbf{c}, Empirical cumulative distribution of patient-level regression errors ($n=108$). Dashed lines indicate the 10-mm threshold.
    \textbf{d}, Unaided inter-reader agreement for T3--4 stage, nodal positivity (N+) and tumour deposits (TD) in 48 upfront-surgery patients. Stacked bars show concordant versus discordant predictions within each experience pair and across all six readers.
   \textbf{e}, Diagnostic accuracy without (grey) and with (orange) RectalFM assistance. Bars represent group means (two readers per group), dots show individual readers, whiskers indicate 95\% percentile CIs and bracket labels denote paired accuracy changes in percentage points. Postoperative pathology served as the reference standard for both panels.}
    \label{fig:fig3_concise}
\end{figure}

We next tested whether preoperative MRI embeddings could predict postoperative histopathology, which was excluded from pretraining. Performance followed an anatomical scale gradient. Frozen representations transferred well to macroscopic staging endpoints, achieving internal and external AUROCs of 0.828 (95\% CI, 0.787--0.867) and 0.806 (95\% CI, 0.741--0.865) for pathological T3--4 stage, 0.841 and 0.719 for pathological tumour deposits ($n=243$ internally), and 0.709 and 0.663 for pathological nodal status. By contrast, discrimination was modest for microscopic cellular endpoints that lack overt macroscopic imaging correlates (lymphovascular invasion, perineural invasion and histological grade), yielding AUROCs of 0.615--0.675 internally and 0.525--0.668 externally (Fig.~\ref{fig:fig2_concise}a,b; Supplementary Table~4).

Because surgical planning and neoadjuvant therapy decisions are also informed by precise tumour localization and size, we evaluated continuous anatomical distance regression (Fig.~\ref{fig:fig2_concise}c). RectalFM achieved the lowest mean absolute error (MAE) across all comparators for both distance to the anal verge ($11.02 \pm 0.73$\,mm internally and $14.20 \pm 0.23$\,mm externally, versus $13.73 \pm 1.31$\,mm and $18.01 \pm 0.76$\,mm for ViT FT) and craniocaudal tumour length ($9.87 \pm 0.39$\,mm and $10.17 \pm 0.22$\,mm, versus $10.48 \pm 0.60$\,mm and $11.07 \pm 0.93$\,mm for ViT FT).

\subsection{Prospective evaluation and AI-assisted reading}
\label{sec:results_prospective_reader}

To evaluate prospective generalizability, we applied the locked RectalFM encoder and downstream heads to 108 consecutively enrolled patients (48 upfront surgery and 60 nCRT; Fig.~\ref{fig:fig3_concise}a). RectalFM achieved a macro-averaged AUROC of 0.804 across the 11 classification endpoints, substantially outperforming ViT FT (0.539) and generalist foundation models (0.517--0.611; Fig.~\ref{fig:fig3_concise}b). Task-specific AUROCs reached 0.886 for MRI T stage, 0.892 for nodal status, 0.893 for MRF involvement and 0.878 for EMVI across the full cohort, alongside 0.957 (95\% CI, 0.895--0.998) for pathological T3--4 stage and 0.733 for pathological nodal involvement in the upfront-surgery subgroup.

Spatial localization accuracy transferred with similar consistency. Prospective regression MAEs were 9.68\,mm (95\% CI, 8.11--11.35) for anal-verge distance and 8.01\,mm (95\% CI, 6.89--9.22) for tumour length, compared with 12.99\,mm and 9.31\,mm for ViT FT (Fig.~\ref{fig:fig3_concise}c). Absolute prediction errors fell within 10\,mm in 63.0\% (68 of 108) of patients for anal-verge distance and 64.8\% (70 of 108) for tumour length.

We next assessed RectalFM-assisted interpretation in six radiologists (two junior, two intermediate and two senior) across the 48 upfront-surgery patients for pathological T3--4 stage, nodal status and tumour deposits. Without assistance, unanimous agreement among all six readers was 43.8\% (21 of 48) for T3--4 stage, 37.5\% (18 of 48) for nodal status and 81.3\% (39 of 48) for tumour deposits (Fig.~\ref{fig:fig3_concise}d). RectalFM assistance improved mean accuracy across all experience levels and endpoints, with the largest gains in T3--4 staging: 15.6 percentage points in both junior (70.8\% to 86.5\%; 95\% CI, 7.3--25.0) and intermediate readers (69.8\% to 85.4\%; 95\% CI, 8.3--24.0), and 8.3 percentage points in senior readers (67.7\% to 76.0\%; 95\% CI, 2.1--14.6; Fig.~\ref{fig:fig3_concise}e). Corresponding gains were 4.2, 11.5 and 1.0 percentage points for nodal status and 1.0, 5.2 and 4.2 percentage points for tumour deposits across junior, intermediate and senior readers, respectively. Across all 864 reader--task assessments, overall accuracy rose from 75.1\% (649 of 864) to 82.5\% (713 of 864).

\begin{figure}[!htbp]
    \centering
    \includegraphics[width=\linewidth]{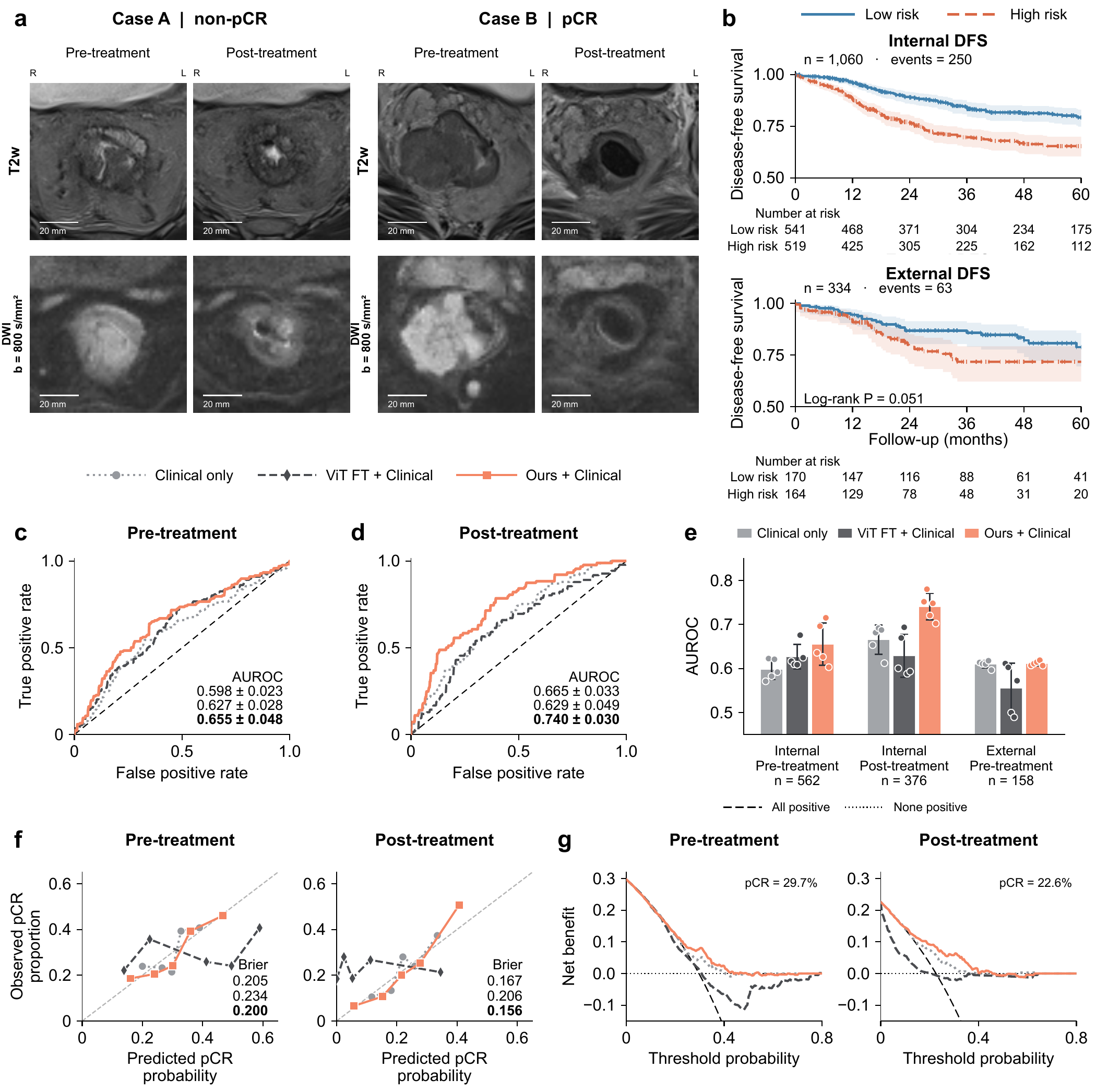}
    \caption{\textbf{Neoadjuvant treatment response prediction and survival risk stratification.}
    \textbf{a}, Paired axial T2-weighted and diffusion-weighted model-input images before and after nCRT in patients with residual tumour (Case A) or pCR (Case B) at resection.
    \textbf{b}, Internal (top) and external (bottom) DFS ($n=1,060/334$; 250/63 events), stratified by training-median Cox risk. Shading indicates 95\% CIs; ticks indicate censoring, with numbers at risk below. The external two-sided log-rank $P$ is shown; OS analyses are in Supplementary Fig.~1.
    \textbf{c},\textbf{d}, Internal mean ROC curves for pCR prediction before (\textbf{c}) and after (\textbf{d}) nCRT.
    \textbf{e}, pCR AUROC in internal pretreatment ($n=562$), internal post-treatment ($n=376$) and external pretreatment ($n=158$) cohorts. 
    \textbf{f}, Pretreatment (left) and post-treatment (right) calibration curves and Brier scores across five equal-frequency bins.
    \textbf{g}, Pretreatment (left) and post-treatment (right) decision-curve net benefit across probability thresholds.
    Clinical only uses {MRI T stage, nodal status, EMVI and tumour location, together with age and registered sex}; all imaging models combine MRI features with {the same covariates}.}
    \label{fig:fig4_concise}
\end{figure}

\subsection{Treatment response prediction and survival risk stratification}
\label{sec:results_outcomes}

Selecting patients with locally advanced rectal cancer for organ-preserving watch-and-wait management requires accurate identification of pCR following nCRT. We evaluated multimodal response models integrating MRI representations with prespecified clinical covariates~\cite{liu2026personalized} (frozen RectalFM versus end-to-end fine-tuned ViT FT, both incorporating the same clinical features) alongside a clinical-only baseline across internal pretreatment ($n=562$; 29.7\% pCR), internal post-nCRT restaging ($n=376$; 22.6\% pCR) and external pretreatment ($n=158$) cohorts (Fig.~\ref{fig:fig4_concise}c--e). On internal pretreatment MRI, RectalFM with clinical covariates provided moderate baseline discrimination (AUROC, 0.655; 95\% CI, {0.606}--{0.705}), outperforming {the clinical-only model} ({0.598}; paired $\Delta\mathrm{AUROC}$, {0.057}; 95\% CI, {0.013}--{0.103}; Fig.~\ref{fig:fig4_concise}c). Discrimination increased substantially on post-nCRT restaging MRI, which directly informs pre-surgical organ-preservation decisions, reaching an AUROC of {0.740} (95\% CI, {0.681}--{0.798}) and surpassing both the {clinical-only baseline} ($\Delta\mathrm{AUROC}$, {0.075}; 95\% CI, {0.022}--{0.131}) and ViT FT with {the same clinical covariates} (AUROC, {0.629}; $\Delta\mathrm{AUROC}$, {0.112}; 95\% CI, {0.037}--{0.187}; Fig.~\ref{fig:fig4_concise}d). In 374 patients with paired scans, AUROC for RectalFM with clinical covariates rose from 0.625 to 0.741 after nCRT (Supplementary Table~6). Figure~\ref{fig:fig4_concise}a shows two representative cases.

\begin{figure}[!htbp]
    \centering
    \includegraphics[width=\linewidth]{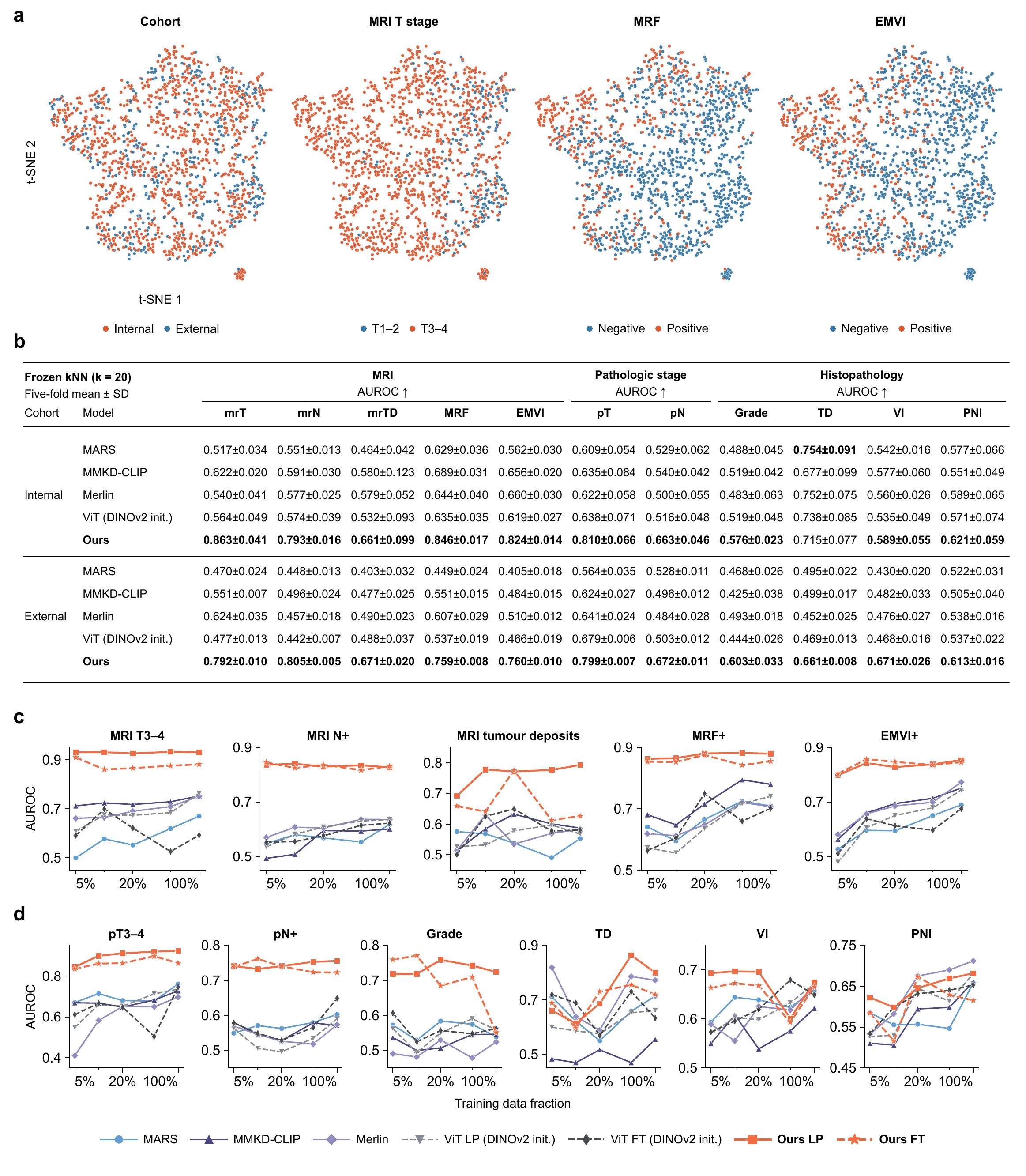}
    \caption{\textbf{Intrinsic feature-space structure and label-efficient transfer.}
    \textbf{a}, Joint $t$-SNE projection of frozen RectalFM features across 1,538 patients ($1,121$ internal; $417$ external), coloured by cohort, MRI T stage, MRF involvement and EMVI status.
    \textbf{b}, Parameter-free classification AUROC using cosine-weighted $k$NN.
    \textbf{c},\textbf{d}, Label-efficiency learning curves across five radiological (\textbf{c}) and six pathological (\textbf{d}) endpoints at 5--100\% training labels. LP, linear probe; FT, full fine-tuning.}
    \label{fig:fig5_concise}
\end{figure}

In the external pretreatment cohort ($n=158$), RectalFM with clinical covariates matched the clinical-only baseline ($0.612 \pm 0.005$ versus $0.610 \pm 0.008$) and outperformed ViT FT with clinical covariates ($0.555 \pm 0.057$; Fig.~\ref{fig:fig4_concise}e). Internally, RectalFM with clinical covariates also achieved lower Brier scores at both pretreatment (0.200) and post-treatment (0.156) time points (Fig.~\ref{fig:fig4_concise}f), with higher net benefit across clinically relevant decision thresholds (Fig.~\ref{fig:fig4_concise}g)~\cite{vickers2006decision,vickers2016netbenefit}.

We next evaluated whether pretreatment MRI alone, without clinical or postoperative pathological covariates, could stratify long-term recurrence risk using $L_2$-penalized Cox models fitted to frozen RectalFM features. In the internal DFS cohort ($n=1,060$; 250 events), this imaging-only model achieved a concordance index (C-index) of $0.639 \pm 0.042$, with training-fold median risk thresholds separating low- and high-risk groups (5-year DFS, 79.2\% versus 65.4\%; Fig.~\ref{fig:fig4_concise}b). When transferred unchanged with its fixed median cutoff to the external DFS cohort ($n=334$; 63 events), the locked model maintained consistent directional risk stratification (C-index, 0.586; 95\% CI, 0.503--0.667; two-sided log-rank $P=0.051$; Fig.~\ref{fig:fig4_concise}b). Complete overall survival (OS) analyses, together with follow-up, event and discrimination summaries for both endpoints, are provided in Supplementary Fig.~1 and Supplementary Table~7.

\subsection{Intrinsic representation quality and label-efficient transfer}
\label{sec:results_label_efficiency}

To inspect intrinsic representation geometry, we projected frozen  RectalFM embeddings from all 1,538 retrospective patients ($n=1,121$ internal; $n=417$ external) using $t$-distributed stochastic neighbour embedding ($t$-SNE)~\cite{vandermaaten2008tsne}. Internal and external examinations overlapped closely across centres while organizing along smooth clinical gradients of T stage, MRF involvement and EMVI status (Fig.~\ref{fig:fig5_concise}a).

We quantified this local neighbourhood structure without task-specific parameter fitting using a cosine-weighted $k$-nearest-neighbour ($k$NN) classifier ($k=20$; Fig.~\ref{fig:fig5_concise}b; Supplementary Table~8). Parameter-free RectalFM $k$NN achieved macro-averaged AUROCs of 0.724 internally and 0.710 externally, nearly matching supervised linear probing externally (0.713) and outperforming MARS, MMKD-CLIP, Merlin and DINOv2 by 18.5 to 23.9 percentage points externally (comparator range, 0.471--0.525).

We further evaluated label efficiency across nested training fractions from 5\% to 100\% on a fixed internal holdout split (Fig.~\ref{fig:fig5_concise}c,d; Supplementary Fig.~4; Supplementary Table~9). Linear probing of frozen RectalFM achieved a mean classification AUROC of 0.764 with only 5\% of training labels and 0.804 with 100\% of labels. At the 5\% label budget, frozen RectalFM (0.764) outperformed every comparator model trained on 100\% of the labelled data, including Merlin (0.672) and ViT FT (0.642). By contrast, end-to-end fine-tuning of the RectalFM backbone (RectalFM FT) degraded performance across all annotation budgets (0.744 versus 0.804 at 100\% labels), confirming the benefit of preserving pretrained representations during downstream adaptation.

\subsection{Robustness to missing MRI sequences and pretraining ablations}
\label{sec:results_robustness_ablation}

\begin{figure}[!htbp]
    \centering
    \includegraphics[width=\linewidth]{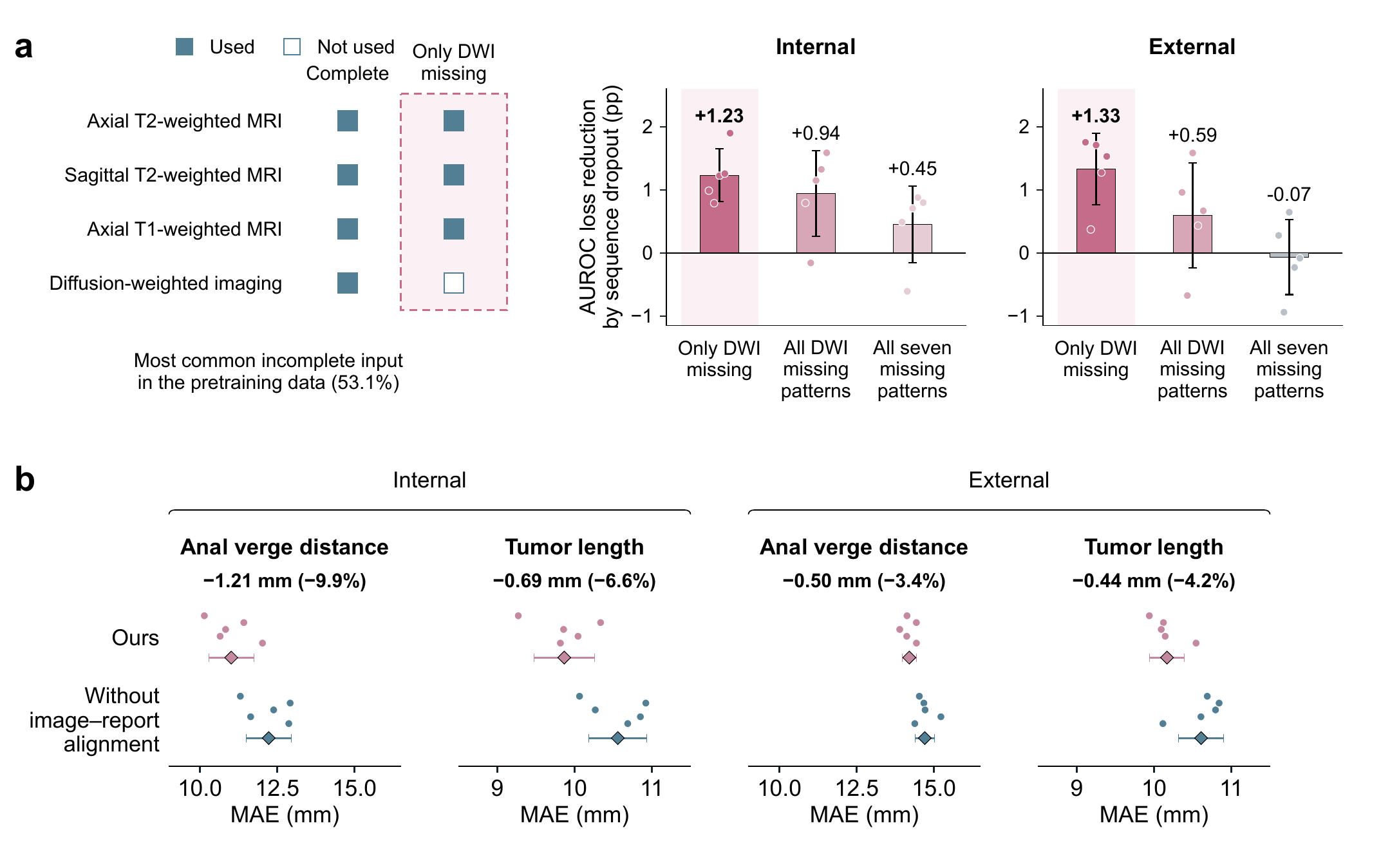}
    \caption{\textbf{Missing-sequence robustness and multimodal pretraining ablations.}
    \textbf{a}, Reduction in missing-input AUROC loss (in percentage points, pp) conferred by sequence-dropout pretraining across isolated DWI deletion, all four DWI-missing patterns and all seven missing-sequence combinations (up to $1,029$ internal and $322$ external patients).
    \textbf{b}, Anatomical regression MAE with and without image--report contrastive alignment for anal-verge distance ($n=1,116/415$) and tumour length ($n=1,118/367$). Dots indicate fold models ($n=5$); bars, diamonds and error bars indicate mean $\pm$ s.d.}
    \label{fig:fig6_concise}
\end{figure}

In clinical practice, rectal MRI examinations frequently lack ancillary sequences owing to susceptibility artefacts, patient motion or abbreviated scanning protocols; in our pretraining repository, isolated absence of DWI accounted for more than half (53.1\%; 2,326 of 4,381) of all incomplete scans (Fig.~\ref{fig:fig6_concise}a). To test whether sequence-dropout pretraining mitigates performance degradation when functional sequences are unavailable at inference, we systematically masked ancillary sequences in complete four-sequence examinations ($n=1,029$ internal; $n=322$ external) while retaining axial T2-weighted imaging. When DWI was withheld, an ablated model trained without sequence dropout suffered mean AUROC drops of 1.63 and 1.76 percentage points internally and externally across the 11 classification tasks, whereas RectalFM restricted this loss to 0.40 and 0.43 percentage points, reducing missing-DWI degradation by 75.6\% in both cohorts (paired loss reductions of $1.23 \pm 0.42$ and $1.33 \pm 0.57$ percentage points; Fig.~\ref{fig:fig6_concise}a). This protective effect extended across all four DWI-absent sequence combinations (mean net gain, 0.94 and 0.59 percentage points internally and externally), whereas performance remained comparable between the two models when DWI was retained (all seven missing-sequence patterns summarized in Supplementary Fig.~5 and Supplementary Table~10). Sequence dropout thus specifically safeguards model performance against the loss of functional diffusion imaging, the most prevalent mode of incomplete acquisition in clinical practice.

Finally, we ablated the multimodal pretraining objectives under naturally available sequence inputs. Incorporating image--report contrastive alignment, which leverages free-text spatial descriptions and anatomical landmarks alongside categorical staging labels, consistently reduced anatomical localization error relative to training without cross-modal alignment: anal-verge distance MAE decreased by 9.9\% internally (12.23 to 11.02\,mm) and 3.4\% externally (14.71 to 14.20\,mm), while tumour-length MAE decreased by 6.6\% (10.56 to 9.87\,mm) and 4.2\% (10.61 to 10.17\,mm; Fig.~\ref{fig:fig6_concise}b).

\section{Discussion}\label{sec:discussion}

In this study, we developed and validated RectalFM, a disease-focused vision--language foundation model learned directly from 21,626 uncurated, multi-sequence clinical rectal MRI examinations paired with routine radiology reports. Extending multimodal vision--language pretraining~\cite{tiu2022expert,acosta2022multimodal} to three-dimensional multi-sequence rectal MRI without manual tumour delineation~\cite{hosny2018artificial}, a single frozen encoder generalized across 1,646 patients from internal, multicentre external and prospective cohorts. Across this clinical continuum, RectalFM consistently outperformed both pan-organ medical foundation models and task-specific end-to-end fine-tuned vision transformers on tumour staging and characterization, while extending to neoadjuvant chemoradiotherapy response prediction and survival risk stratification.

A central finding of our work is the marked generalization gap between domain-specialized pretraining and generalist medical foundation models~\cite{moor2023foundation,qiu2026mars,wang2026mmkdclip,blankemeier2026merlin}. Although generalist backbones and end-to-end fine-tuned vision transformers achieved moderate discrimination internally, both deteriorated sharply toward chance under external multicentre and prospective distribution shifts. Pan-organ pretraining distributes representational capacity across coarse anatomical and modality-level distinctions~\cite{mulliqi2026comparative,zhang2024challenges}, leaving it poorly sensitive to the subtle peritumoural phenotypes, such as millimetre-scale muscularis propria invasion, mesorectal fascia encroachment or serpiginous extramural vascular signal, that govern rectal cancer staging~\cite{smith2008prognostic,patel2011mercury,taylor2014mercury}. 

Concentrating pretraining within a dedicated oncological domain~\cite{kondepudi2026health,tao2026renalclip} organized multi-institutional examinations along clinically coherent feature gradients, to the point that parameter-free nearest-neighbour retrieval externally nearly matched supervised linear probing. This well-structured manifold explains both why adapting RectalFM with just 5\% of downstream labels surpassed all comparator models trained on full datasets and why keeping the backbone frozen consistently outperformed end-to-end fine-tuning. Consistent with representation-learning theory, unconstrained fine-tuning on modest clinical cohorts can distort pretrained geometry~\cite{kumar2022finetuning} and amplify shortcut learning on scanner- or centre-specific cues~\cite{geirhos2020shortcut,castro2020causality}, whereas lightweight linear probing preserves domain-invariant clinical semantics.

Our architectural and ablation analyses also distill practical design principles for real-world MRI foundation models, where incomplete protocols remain a pervasive barrier to deployment~\cite{acosta2022multimodal}. Routine rectal examinations vary in slice coverage and frequently omit ancillary sequences owing to motion or susceptibility artefacts; in our pretraining archive, over one-fifth of studies were incomplete, most commonly lacking DWI. Pairing masked cross-sequence attention with random sequence dropout enabled the encoder to leverage cross-modality redundancy, eliminating roughly three-quarters of the performance drop caused by missing DWI across both internal and external cohorts. Equally instructive is the division of labour across pretraining objectives. Structured staging labels anchored categorical invasion boundaries, whereas free-text image--report contrastive alignment~\cite{radford2021clip,tiu2022expert} supplied continuous spatial context relative to rectal landmarks and consistently sharpened anatomical distance localization. 

Clinically, RectalFM maps onto sequential decision points in international rectal cancer guidelines~\cite{glynnejones2017rectal,beets2018magnetic}. At baseline staging, reliable stratification of locally advanced T3--4 tumours, nodal dissemination, MRF threat and EMVI supports selective neoadjuvant intensification~\cite{glynnejones2017rectal,taylor2014mercury,smith2008prognostic}, while sub-centimetre prospective localization of distance to the anal verge directly informs sphincter-preserving surgical planning. Importantly, frozen baseline embeddings transferred to postoperative histopathology in upfront-surgery patients despite never seeing pathological labels during pretraining, indicating that the learned representations capture biologically grounded tissue invasion instead of replicating radiological reporting heuristics. Following nCRT, selecting candidates for watch-and-wait management~\cite{verheij2024opra} is challenging because radiation-induced fibrosis and oedema mimic viable tumour on T2-weighted imaging alone~\cite{patel2011mercury,beets2018magnetic}. By integrating multi-sequence restaging context (including DWI) with clinical covariates, RectalFM substantially improved pCR discrimination from baseline to post-treatment imaging in longitudinally paired patients, alongside improved probability calibration and decision-curve net benefit~\cite{vickers2006decision,vickers2016netbenefit}.

The paired reader study extends our evaluation to AI-assisted MRI interpretation~\cite{rajpurkar2022ai}. Consistent with recognized inter-observer variability in rectal MRI staging~\cite{beets2018magnetic}, unassisted unanimity was limited for T3--4 and nodal assessment. With RectalFM assistance, diagnostic accuracy improved across all experience levels and pathological endpoints, led by substantial gains in T3--4 staging among junior and intermediate radiologists. Together, these findings highlight RectalFM as a promising decision-support adjunct for clinical staging, laying the groundwork for prospective studies evaluating workflow efficiency and patient outcomes.

Several limitations warrant consideration. First, pretraining relied on routine radiology reports instead of universal histopathological ground truth, introducing unavoidable reader variability and institutional reporting conventions~\cite{beets2018magnetic,rajpurkar2022ai}; even so, consistent generalization across six external centres and upfront-surgery pathology cohorts suggests that large-scale multimodal pretraining amortizes individual reporting noise. Second, discrimination remained modest for purely microscopic phenotypes (lymphovascular invasion, perineural invasion and histological grade), reflecting the physical resolution boundary of macroscopic rectal MRI in resolving cellular-scale invasion. Likewise, modest baseline-only external pCR transfer, the absence of an external post-nCRT restaging cohort and modest external DFS risk separation under limited follow-up events underscore that single-timepoint imaging captures only part of intrinsic radiosensitivity and micrometastatic biology. Coupling explicit longitudinal delta-representations across serial MRI with endoscopic imaging, digital biopsy pathomics and circulating tumour DNA within multimodal precision-oncology frameworks~\cite{boehm2022harnessing,acosta2022multimodal} represents a natural next step. The reader study assessed binary staging decisions in 48 upfront-surgery patients across six radiologists (two per experience level), limiting statistical power for experience-stratified comparisons. Larger multi-centre reader studies incorporating continuous confidence scoring are warranted to confirm generalizability across broader clinical settings. Finally, broader international validation across diverse scanner ecosystems~\cite{castro2020causality}, dedicated high-resolution oblique axial T2 protocols~\cite{glynnejones2017rectal,beets2018magnetic} and prospective interventional trials~\cite{rajpurkar2022ai} will be required to establish clinical benefit on patient outcomes.

RectalFM shows that mining routine, uncurated hospital imaging archives alongside clinical reports can yield a compact, label-efficient and protocol-resilient foundation model that transfers across institutions and clinical tasks. As health systems accumulate longitudinal multimodal records, disease-focused foundation models offer a practical route towards embedding reliable quantitative decision support into routine oncological care.
\section{Methods}\label{sec:methods}

The study followed the Declaration of Helsinki and complied with all relevant ethical regulations. The study was approved by the ethics committee of Shanghai Cancer Center, Fudan University. For the retrospective component, the committee waived the requirement for informed consent because all data were de-identified before analysis and their use posed no additional risk to participants. All participants in the prospective cohort provided their written informed consent. Model predictions were not used to alter diagnostic examinations, surgical management, or pharmacologic treatment.

\subsection{Study design and patient cohorts}
\label{sec:methods_cohorts}
We retrospectively identified patients who underwent rectal MRI at Fudan University Shanghai Cancer Center (FUSCC) from January 2011 through January 2026.  Patients were eligible if they had histologically confirmed rectal adenocarcinoma on biopsy or examination of a surgical specimen and had undergone rectal MRI with a formal radiology report. Eligibility for each downstream task also required the surgical pathology or follow-up data needed to establish the corresponding reference standard. We excluded patients with non-adenocarcinoma histologies (e.g., squamous cell carcinoma, neuroendocrine tumors, lymphoma, or gastrointestinal stromal tumors) or with MRI examinations of insufficient quality for interpretation. External cohorts were contributed by six centres: Shanghai Changhai Hospital (SCH), Nantong Tumor Hospital (NTH), the First Affiliated Hospital of Soochow University (FAHSU), Shuguang Hospital Affiliated to Shanghai University of Traditional Chinese Medicine (SGH), Sir Run Run Shaw Hospital (SRRSH), and Fudan University Zhongshan Hospital (FUZS). The prospective cohort was recruited at FUSCC in October 2026.  
We assembled 21,626 rectal MRI examinations (81,891 sequence volumes) from 12,906 patients for pretraining and split them at the patient level into training (19,418 examinations; 11,610 patients) and validation (2,208 examinations; 1,296 patients) sets. Downstream evaluation used non-overlapping patients across an internal cohort ($n=1,121$), six external cohorts ($n=417$) and a prospective cohort ($n=108$). No patient in either pretraining split was included in any downstream evaluation cohort. Each endpoint was evaluated on patients with an eligible scan and a verified reference label.

\subsection{MRI preprocessing and localization}
\label{sec:methods_data}

Each examination was organized into four standardized sequence slots, $\mathcal{S} = \{\mathrm{T2}_{\mathrm{ax}}, \mathrm{T2}_{\mathrm{sag}}, \mathrm{T1}_{\mathrm{ax}}, \mathrm{DWI}\}$, with binary availability mask $\mathbf{m} = (m_s)_{s \in \mathcal{S}} \in \{0,1\}^4$ subject to $m_{\mathrm{T2}_{\mathrm{ax}}} = 1$. 
We localized the primary region on $\mathrm{T2}_{\mathrm{ax}}$ using a five-model RectoMap ensemble (\url{https://github.com/perrasimon/RectoMap}), computing the voxelwise mask union $M_{\mathrm{union}} = \bigcup_{j=1}^{5} M_j$ and expanding its in-plane bounding box by $35\,\mathrm{mm}$ across the full craniocaudal extent (defaulting to the predicted mesorectum or full field of view when $M_{\mathrm{union}} = \varnothing$). Cropped volumes were resampled to $1 \times 1 \times 3\,\mathrm{mm}$ in right--anterior--superior orientation, nonzero voxel intensities were clipped to $[q_{0.5}, q_{99.5}]$ and min--max scaled to $[0,1]$. Valid slices $\{I_{s,i}\}_{i=1}^{N_s}$ (axial for $\mathrm{T2}_{\mathrm{ax}}, \mathrm{T1}_{\mathrm{ax}}, \mathrm{DWI}$; sagittal for $\mathrm{T2}_{\mathrm{sag}}$) were aspect-ratio resized and zero-padded to $I_{s,i} \in \mathbb{R}^{224 \times 224}$; sequences with $m_s = 0$ were zero-filled and masked in attention (Supplementary Methods~1).

\subsection{Report supervision and clinical endpoints}
\label{sec:methods_endpoints}

Pretraining examinations were paired with routine radiology reports  and parsed into 11 categorical phenotypes (Supplementary Methods~2). Postoperative pathology, treatment response and survival outcomes were excluded from pretraining.

Downstream labels were curated independently from institutional clinical and pathological databases: binary radiological and pathological T stage (T3--4 versus T1--2), nodal status (N+ versus N0), tumour deposits, MRF involvement, EMVI, lymphovascular invasion, perineural invasion and histological grade (high-to-moderate versus low-to-moderate or poor), plus anal-verge distance and craniocaudal tumour length (mm). Pathological tasks included only upfront radical-surgery patients without neoadjuvant therapy. In nCRT cohorts, pCR was defined as ypT0N0 without viable residual tumour cells; restaging scans were linked to surgical pathology reports issued 30--365 days after baseline imaging, selecting the latest scan within 180 days before pathology reporting. OS and DFS were obtained from verified clinical follow-up records.

\subsection{RectalFM architecture and pretraining}
\label{sec:methods_pretraining}

RectalFM maps each multi-sequence examination $X = (\{I_{s,i}\}_{i=1}^{N_s})_{s \in \mathcal{S}}$ to an embedding $\mathbf{z}_{\mathrm{img}} \in \mathbb{R}^{d}$ ($d=768$) in three stages. First, a shared DINOv2-initialized ViT-B/14 encoder~\cite{oquab2024dinov2} maps each 3-channel-replicated slice $I_{s,i}$ to $H_{s,i} \in \mathbb{R}^{17 \times d}$ (global class token plus a $4 \times 4$ coverage-weighted pooled patch grid), augmented with physical slice-coordinate, normalized in-plane and token-type embeddings. Second, within each available sequence $s$, learnable queries $Q_{\mathrm{seq}} \in \mathbb{R}^{16 \times d}$ attend to $\bigcup_{i=1}^{N_s} H_{s,i}$ across two cross-attention blocks (12 heads), followed by an attentive readout query producing $\mathbf{h}_s \in \mathbb{R}^{d}$. Third, adding sequence-identity embeddings $\mathbf{e}_s \in \mathbb{R}^{d}$, the sequence set $\{\mathbf{h}_s + \mathbf{e}_s\}_{s \in \mathcal{S}}$ passes through two masked cross-sequence transformer blocks (masked by $\mathbf{m}$) and an examination-level readout query to yield $\mathbf{z}_{\mathrm{img}}$.

Paired radiology reports (truncated to 512 tokens) were encoded with BiomedBERT~\cite{gu2022biomedbert} adapted via LoRA ($r=8$, scaling $16$)~\cite{hu2022lora} on query and value projections, yielding $\mathbf{z}_{\mathrm{txt}}$. Linear projections and $L_2$ normalization mapped both modalities onto the shared unit hypersphere $\mathbb{S}^{511} \subset \mathbb{R}^{512}$ ($\tilde{\mathbf{z}}_{\mathrm{img}}, \tilde{\mathbf{z}}_{\mathrm{txt}} \in \mathbb{S}^{511}$), aligned via symmetric InfoNCE loss $\mathcal{L}_{\mathrm{align}}$~\cite{radford2021clip} with learnable inverse temperature $\tau^{-1} \le 100$. Same-patient pairs and examinations sharing identical $(\mathrm{T}, \mathrm{N}, \mathrm{EMVI}, \mathrm{MRF})$ labels were masked from the negative set.

Each training step evaluated two views $v \in \{\mathrm{full}, \mathrm{drop}\}$ per examination: the naturally available mask $\mathbf{m}$ and a dropout mask $\mathbf{m}_{\mathrm{drop}}$ randomly zeroing a non-empty subset of available ancillary sequences while keeping $m_{\mathrm{T2}_{\mathrm{ax}}} = 1$. The composite pretraining objective was:
\begin{equation}
\mathcal{L}=
\sum_{v\in\{\mathrm{full},\mathrm{drop}\}}
\left(\mathcal{L}_{\mathrm{report}}^{(v)}
+\lambda_{\mathrm{align}}\mathcal{L}_{\mathrm{align}}^{(v)}\right)
+\lambda_{\mathrm{DINO}}\mathcal{L}_{\mathrm{DINO}}
+\lambda_{\mathrm{iBOT}}\mathcal{L}_{\mathrm{iBOT}},
\label{eq:pretraining_loss}
\end{equation}
where $\lambda_{\mathrm{align}}=0.2$ and $\lambda_{\mathrm{DINO}}=\lambda_{\mathrm{iBOT}}=0.1$ after a 1-epoch linear warm-up. Here, $\mathcal{L}_{\mathrm{report}}$ combines the mean cross-entropy over available categorical report attributes with smooth-$L_1$ loss on normalized tumour length $\ell/100$, while $\mathcal{L}_{\mathrm{DINO}}$ and $\mathcal{L}_{\mathrm{iBOT}}$~\cite{caron2021dino,zhou2022ibot} apply slice-level self-distillation to up to four slices per sequence over $K=8,192$ prototypes. We trained RectalFM with AdamW (batch size 32, 20-epoch cosine schedule, 6-epoch warm-up before joint query-pooling optimization; Supplementary Methods~3; Supplementary Table~3), selected the checkpoint minimizing validation $\mathcal{L}_{\mathrm{report}} + \lambda_{\mathrm{align}}\mathcal{L}_{\mathrm{align}}$ (epoch 8), and froze it for all downstream evaluations.

\subsection{Tumour characterization and comparator models}
\label{sec:methods_evaluation}

On the 13 tumour-characterization tasks, we fitted $L_2$-penalized logistic regression or ridge regression heads to standardized frozen embeddings $\mathbf{z}_{\mathrm{img}} \in \mathbb{R}^{768}$ in internal five-fold cross-validation ($n=1,121$). The five fitted fold models were locked and applied directly to external and prospective cohorts (Supplementary Tables~3--5).

We benchmarked RectalFM on identical preprocessed inputs and splits against frozen MARS~\cite{qiu2026mars} (3D Swin, $96^3$ input, MMKD-CLIP~\cite{wang2026mmkdclip} (ViT-B/16, Merlin~\cite{blankemeier2026merlin} (inflated 3D ResNet-152, $224\times224\times160$ input, and a DINOv2 ViT-B/14 baseline under frozen linear probing (ViT LP) and full end-to-end fine-tuning (ViT FT), plus end-to-end RectalFM FT in label-efficiency experiments. For all comparator backbones, examination features were formed as $\mathbf{z}_{\mathrm{cat}} = [\mathbf{h}_{\mathrm{T2}_{\mathrm{ax}}} \,\|\, \mathbf{h}_{\mathrm{T2}_{\mathrm{sag}}} \,\|\, \mathbf{h}_{\mathrm{T1}_{\mathrm{ax}}} \,\|\, \mathbf{h}_{\mathrm{DWI}} \,\|\, \bar{\mathbf{h}}]$, where $\mathbf{h}_s = \mathbf{0}$ if $m_s = 0$ and $\bar{\mathbf{h}} = (\sum_{s \in \mathcal{S}} m_s \mathbf{h}_s)/(\sum_{s \in \mathcal{S}} m_s)$. Fine-tuned models used AdamW (batch size 8) with validation early stopping (Supplementary Methods~4).

\subsection{Treatment response and survival modelling}
\label{sec:methods_outcomes}

We evaluated pCR prediction in internal pretreatment ($n=562$), internal post-nCRT ($n=376$; $n=374$ paired) and external pretreatment ($n=158$) cohorts via five-fold cross-validation keeping paired visits in the same fold. Informed by prior neoadjuvant response modelling in locally advanced rectal cancer~\cite{liu2026personalized}, we prespecified a clinical covariate vector $\mathbf{c}$ comprising tumour features from the corresponding pretreatment or post-treatment MRI report (MRI T stage, nodal status, EMVI and tumour location), age transformed as $(\mathrm{age}-60)/10$, and registered sex. For RectalFM, a lightweight $L_2$-penalized logistic fusion head (optimized via L-BFGS-B) jointly combined frozen imaging representations $\mathbf{z}_{\mathrm{img}}$ with $\mathbf{c}$. Comparators were penalized logistic regression on $\mathbf{c}$ alone and end-to-end ViT FT incorporating $\mathbf{c}$; the five fitted internal models were applied unchanged externally (Supplementary Fig.~2; Supplementary Table~6). Paired scans in Fig.~\ref{fig:fig4_concise}a were slice-matched via rectal T2 rigid registration (Supplementary Methods~5).

For OS ($n=970$ internal; $n=240$ external) and DFS ($n=1,060$ internal; $n=334$ external), we fitted image-only Cox proportional-hazards models $h(t \mid \mathbf{z}_{\mathrm{img}}) = h_0(t)\exp(\boldsymbol{\beta}^\top \mathbf{z}_{\mathrm{img}})$ maximizing the Breslow partial log-likelihood minus $\frac{\alpha}{2}\|\boldsymbol{\beta}\|_2^2$ on standardized frozen embeddings in five-fold cross-validation. Internal risk groups were split at each training-fold median of $\boldsymbol{\beta}^\top \mathbf{z}_{\mathrm{img}}$; externally, a single Cox model fitted on the full internal cohort and its training-median cutoff were applied unchanged.

\subsection{Representation, label-efficiency and ablation analyses}
\label{sec:methods_analyses}

On all 1,538 retrospective patients, we projected frozen $\mathbf{z}_{\mathrm{img}}$ using $t$-SNE (50 principal components, perplexity 30, 2,000 iterations; Supplementary Fig.~3)~\cite{vandermaaten2008tsne}. For parameter-free $k$NN ($k=20$; Supplementary Table~8)~\cite{oquab2024dinov2}, given $L_2$-normalized query $\hat{\mathbf{z}} = \mathbf{z}_{\mathrm{img}} / \|\mathbf{z}_{\mathrm{img}}\|_2$ and its $k$ nearest reference neighbours $\mathcal{N}_k(\hat{\mathbf{z}})$ (from the four training folds internally or all five folds externally), predictions were computed as $\hat{y} = \sum_{j \in \mathcal{N}_k(\hat{\mathbf{z}})} w_j y_j$ with weights $w_j \propto \exp(\hat{\mathbf{z}}^\top \hat{\mathbf{z}}_j / \tau_k)$ and $\tau_k = 0.07$. Label efficiency was evaluated across nested, outcome-stratified training fractions $\rho \in \{0.05, 0.10, 0.20, 0.50, 1.00\}$ on a shared fixed internal holdout split (Supplementary Fig.~4; Supplementary Table~9).

Missing-sequence robustness was tested on complete four-sequence scans ($n=1,029$ internal; $n=322$ external) across all eight masks $\mathbf{m}$ with $m_{\mathrm{T2}_{\mathrm{ax}}}=1$, using the locked linear heads. For model $\mathcal{M}$ and mask $\mathbf{m}$, we defined degradation relative to the complete input $\mathbf{1}=(1,1,1,1)$ as $\Delta\mathrm{AUROC}_{\mathrm{loss}}(\mathcal{M}, \mathbf{m}) = \mathrm{AUROC}(\mathcal{M}, \mathbf{1}) - \mathrm{AUROC}(\mathcal{M}, \mathbf{m})$, and net dropout gain as $\Delta_{\mathrm{gain}}(\mathbf{m}) = \Delta\mathrm{AUROC}_{\mathrm{loss}}(\mathcal{M}_{\mathrm{no\text{-}drop}}, \mathbf{m}) - \Delta\mathrm{AUROC}_{\mathrm{loss}}(\mathcal{M}_{\mathrm{RectalFM}}, \mathbf{m})$, averaged across the 11 classification tasks. Two pretraining ablations were trained under identical splits and schedules: disabling sequence dropout ($v \in \{\mathrm{full}\}$ only) and setting $\lambda_{\mathrm{align}} = 0$ (Supplementary Figs.~5--7; Supplementary Tables~10 and 11).

\subsection{Prospective evaluation and reader study}
\label{sec:methods_clinical_validation}

We prospectively enrolled 108 consecutive patients undergoing baseline rectal MRI ($\mathrm{T2}_{\mathrm{ax}}$, $n=108$; $\mathrm{T2}_{\mathrm{sag}}$, $n=96$; $\mathrm{T1}_{\mathrm{ax}}$, $n=83$; $\mathrm{DWI}$, $n=97$) and applied the locked checkpoints, standardization parameters and task heads directly to automated preprocessing outputs. Radiological and regression endpoints used all 108 patients; pathological endpoints used the 48 upfront-surgery patients ($n=47$ for grade; 60 proceeded to nCRT).

The reader study evaluated the 48 upfront-surgery patients from the prospective cohort using postoperative pathology as the reference standard for T3--4 versus T1--2 stage (28 positive), nodal positivity (14 positive) and tumour deposits (6 positive). Six radiologists (two junior, two intermediate and two senior) independently evaluated all cases unaided and with RectalFM assistance, remaining blinded to pathological outcomes and other readers' assessments in both sessions. During the assisted session, scoring sheets displayed task-specific RectalFM scores (mean output of the five fixed prediction heads multiplied by 100), and readers recorded final binary staging decisions. All 1,728 binary decisions across readers, tasks and reading conditions were complete and included in the analysis.

\subsection{Statistical analysis}
\label{sec:methods_statistics}

We evaluated classification by AUROC (macro-averaged across 11 tasks), regression by MAE (mm) and survival by Harrell C-index, reporting mean $\pm$ s.d. across five internal folds or five locked models externally and prospectively. Single-model and paired 95\% CIs used outcome-stratified patient bootstrapping ($1,000$--$5,000$ replicates). Treatment response models were additionally evaluated by five-bin calibration, Brier score and decision-curve analysis ($t \in [0, 0.80]$)~\cite{vickers2006decision,vickers2016netbenefit}. Survival follow-up used reverse Kaplan--Meier, survival curves used Kaplan--Meier with log--log 95\% CIs, and external group separation used two-sided log-rank tests. Analyses ran in Python v3.10.12 (PyTorch v2.3.0, Transformers v4.44.2, scikit-learn v1.5.2, scikit-survival v0.23.1, lifelines v0.30.0) on NVIDIA A100 GPUs.

\section{Data availability}
\label{sec:data_availability}
Restrictions apply to the availability of the developmental and validation datasets. 
These datasets were used with participants' permission for the present study and are not publicly available. 
De-identified data may be made available for research purposes from the corresponding authors upon reasonable request 
and subject to institutional and ethical approvals.

\section{Code availability}
\label{sec:code_availability}
The code to reproduce the results is available at
\href{https://github.com/Jia7878/RectalFM}{\texttt{github.com/Jia7878/RectalFM}}.

\bibliography{sn-bibliography}


\begin{thebibliography}{35}
\ifx \bisbn   \undefined \def \bisbn  #1{ISBN #1}\fi
\ifx \binits  \undefined \def \binits#1{#1}\fi
\ifx \bauthor  \undefined \def \bauthor#1{#1}\fi
\ifx \batitle  \undefined \def \batitle#1{#1}\fi
\ifx \bjtitle  \undefined \def \bjtitle#1{#1}\fi
\ifx \bvolume  \undefined \def \bvolume#1{\textbf{#1}}\fi
\ifx \byear  \undefined \def \byear#1{#1}\fi
\ifx \bissue  \undefined \def \bissue#1{#1}\fi
\ifx \bfpage  \undefined \def \bfpage#1{#1}\fi
\ifx \blpage  \undefined \def \blpage #1{#1}\fi
\ifx \burl  \undefined \def \burl#1{\textsf{#1}}\fi
\ifx \doiurl  \undefined \def \doiurl#1{\url{https://doi.org/#1}}\fi
\ifx \betal  \undefined \def \betal{\textit{et al.}}\fi
\ifx \binstitute  \undefined \def \binstitute#1{#1}\fi
\ifx \binstitutionaled  \undefined \def \binstitutionaled#1{#1}\fi
\ifx \bctitle  \undefined \def \bctitle#1{#1}\fi
\ifx \beditor  \undefined \def \beditor#1{#1}\fi
\ifx \bpublisher  \undefined \def \bpublisher#1{#1}\fi
\ifx \bbtitle  \undefined \def \bbtitle#1{#1}\fi
\ifx \bedition  \undefined \def \bedition#1{#1}\fi
\ifx \bseriesno  \undefined \def \bseriesno#1{#1}\fi
\ifx \blocation  \undefined \def \blocation#1{#1}\fi
\ifx \bsertitle  \undefined \def \bsertitle#1{#1}\fi
\ifx \bsnm \undefined \def \bsnm#1{#1}\fi
\ifx \bsuffix \undefined \def \bsuffix#1{#1}\fi
\ifx \bparticle \undefined \def \bparticle#1{#1}\fi
\ifx \barticle \undefined \def \barticle#1{#1}\fi
\bibcommenthead
\ifx \bconfdate \undefined \def \bconfdate #1{#1}\fi
\ifx \botherref \undefined \def \botherref #1{#1}\fi
\ifx \url \undefined \def \url#1{\textsf{#1}}\fi
\ifx \bchapter \undefined \def \bchapter#1{#1}\fi
\ifx \bbook \undefined \def \bbook#1{#1}\fi
\ifx \bcomment \undefined \def \bcomment#1{#1}\fi
\ifx \oauthor \undefined \def \oauthor#1{#1}\fi
\ifx \citeauthoryear \undefined \def \citeauthoryear#1{#1}\fi
\ifx \endbibitem  \undefined \def \endbibitem {}\fi
\ifx \bconflocation  \undefined \def \bconflocation#1{#1}\fi
\ifx \arxivurl  \undefined \def \arxivurl#1{\textsf{#1}}\fi
\csname PreBibitemsHook\endcsname

%%% 1
\bibitem[\protect\citeauthoryear{Hofheinz et~al.}{2025}]{hofheinz2025localised}
\begin{barticle}
\bauthor{\bsnm{Hofheinz}, \binits{R.-D.}},
\bauthor{\bsnm{Fokas}, \binits{E.}},
\bauthor{\bsnm{Benhaim}, \binits{L.}},
\bauthor{\bsnm{Price}, \binits{T.J.}},
\bauthor{\bsnm{Arnold}, \binits{D.}},
\bauthor{\bsnm{Beets-Tan}, \binits{R.}},
\bauthor{\bsnm{Guren}, \binits{M.G.}},
\bauthor{\bsnm{Hospers}, \binits{G.A.P.}},
\bauthor{\bsnm{Lonardi}, \binits{S.}},
\bauthor{\bsnm{Nagtegaal}, \binits{I.D.}}, \betal:
\batitle{Localised rectal cancer: {ESMO} clinical practice guideline for diagnosis, treatment and follow-up}.
\bjtitle{Annals of Oncology}
\bvolume{36}(\bissue{9}),
1007--1024
(\byear{2025})
\end{barticle}
\endbibitem

%%% 2
\bibitem[\protect\citeauthoryear{Taylor et~al.}{2014}]{taylor2014mercury}
\begin{barticle}
\bauthor{\bsnm{Taylor}, \binits{F.G.M.}},
\bauthor{\bsnm{Quirke}, \binits{P.}},
\bauthor{\bsnm{Heald}, \binits{R.J.}},
\bauthor{\bsnm{Moran}, \binits{B.J.}},
\bauthor{\bsnm{Blomqvist}, \binits{L.}},
\bauthor{\bsnm{Swift}, \binits{I.R.}},
\bauthor{\bsnm{Sebag-Montefiore}, \binits{D.}},
\bauthor{\bsnm{Tekkis}, \binits{P.}},
\bauthor{\bsnm{Brown}, \binits{G.}}:
\batitle{Preoperative magnetic resonance imaging assessment of circumferential resection margin predicts disease-free survival and local recurrence: 5-year follow-up results of the {MERCURY} study}.
\bjtitle{Journal of Clinical Oncology}
\bvolume{32}(\bissue{1}),
34--43
(\byear{2014})
\end{barticle}
\endbibitem

%%% 3
\bibitem[\protect\citeauthoryear{Patel et~al.}{2011}]{patel2011mercury}
\begin{barticle}
\bauthor{\bsnm{Patel}, \binits{U.B.}},
\bauthor{\bsnm{Taylor}, \binits{F.}},
\bauthor{\bsnm{Blomqvist}, \binits{L.}},
\bauthor{\bsnm{George}, \binits{C.}},
\bauthor{\bsnm{Evans}, \binits{H.}},
\bauthor{\bsnm{Tekkis}, \binits{P.}},
\bauthor{\bsnm{Quirke}, \binits{P.}},
\bauthor{\bsnm{Sebag-Montefiore}, \binits{D.}},
\bauthor{\bsnm{Moran}, \binits{B.}},
\bauthor{\bsnm{Heald}, \binits{R.}}, \betal:
\batitle{Magnetic resonance imaging--detected tumor response for locally advanced rectal cancer predicts survival outcomes: {MERCURY} experience}.
\bjtitle{Journal of Clinical Oncology}
\bvolume{29}(\bissue{28}),
3753--3760
(\byear{2011})
\end{barticle}
\endbibitem

%%% 4
\bibitem[\protect\citeauthoryear{Beets-Tan et~al.}{2018}]{beets2018magnetic}
\begin{barticle}
\bauthor{\bsnm{Beets-Tan}, \binits{R.G.H.}},
\bauthor{\bsnm{Lambregts}, \binits{D.M.J.}},
\bauthor{\bsnm{Maas}, \binits{M.}},
\bauthor{\bsnm{Bipat}, \binits{S.}},
\bauthor{\bsnm{Barbaro}, \binits{B.}},
\bauthor{\bsnm{Curvo-Semedo}, \binits{L.}},
\bauthor{\bsnm{Fenlon}, \binits{H.M.}},
\bauthor{\bsnm{Gollub}, \binits{M.J.}},
\bauthor{\bsnm{Gourtsoyianni}, \binits{S.}},
\bauthor{\bsnm{Halligan}, \binits{S.}}, \betal:
\batitle{Magnetic resonance imaging for clinical management of rectal cancer: Updated recommendations from the 2016 european society of gastrointestinal and abdominal radiology ({ESGAR}) consensus meeting}.
\bjtitle{European Radiology}
\bvolume{28}(\bissue{4}),
1465--1475
(\byear{2018})
\end{barticle}
\endbibitem

%%% 5
\bibitem[\protect\citeauthoryear{Horvat et~al.}{2018}]{horvat2018radiomics}
\begin{barticle}
\bauthor{\bsnm{Horvat}, \binits{N.}},
\bauthor{\bsnm{Veeraraghavan}, \binits{H.}},
\bauthor{\bsnm{Khan}, \binits{M.}},
\bauthor{\bsnm{Blazic}, \binits{I.}},
\bauthor{\bsnm{Zheng}, \binits{J.}},
\bauthor{\bsnm{Capanu}, \binits{M.}},
\bauthor{\bsnm{Sala}, \binits{E.}},
\bauthor{\bsnm{Garcia-Aguilar}, \binits{J.}},
\bauthor{\bsnm{Gollub}, \binits{M.J.}},
\bauthor{\bsnm{Petkovska}, \binits{I.}}:
\batitle{{MR} imaging of rectal cancer: Radiomics analysis to assess treatment response after neoadjuvant therapy}.
\bjtitle{Radiology}
\bvolume{287}(\bissue{3}),
833--843
(\byear{2018})
\end{barticle}
\endbibitem

%%% 6
\bibitem[\protect\citeauthoryear{Hosny et~al.}{2018}]{hosny2018artificial}
\begin{barticle}
\bauthor{\bsnm{Hosny}, \binits{A.}},
\bauthor{\bsnm{Parmar}, \binits{C.}},
\bauthor{\bsnm{Quackenbush}, \binits{J.}},
\bauthor{\bsnm{Schwartz}, \binits{L.H.}},
\bauthor{\bsnm{Aerts}, \binits{H.J.W.L.}}:
\batitle{Artificial intelligence in radiology}.
\bjtitle{Nature Reviews Cancer}
\bvolume{18}(\bissue{8}),
500--510
(\byear{2018})
\end{barticle}
\endbibitem

%%% 7
\bibitem[\protect\citeauthoryear{Jiang et~al.}{2023}]{jiang2023rectal_mri}
\begin{barticle}
\bauthor{\bsnm{Jiang}, \binits{X.}},
\bauthor{\bsnm{Zhao}, \binits{H.}},
\bauthor{\bsnm{Saldanha}, \binits{O.L.}},
\bauthor{\bsnm{Nebelung}, \binits{S.}},
\bauthor{\bsnm{Kuhl}, \binits{C.}},
\bauthor{\bsnm{Amygdalos}, \binits{I.}},
\bauthor{\bsnm{Lang}, \binits{S.A.}},
\bauthor{\bsnm{Wu}, \binits{X.}},
\bauthor{\bsnm{Meng}, \binits{X.}},
\bauthor{\bsnm{Truhn}, \binits{D.}}, \betal:
\batitle{An {MRI} deep learning model predicts outcome in rectal cancer}.
\bjtitle{Radiology}
\bvolume{307}(\bissue{5}),
e222223
(\byear{2023})
\end{barticle}
\endbibitem

%%% 8
\bibitem[\protect\citeauthoryear{Qiu et~al.}{2026}]{qiu2026mars}
\begin{barticle}
\bauthor{\bsnm{Qiu}, \binits{Z.}},
\bauthor{\bsnm{Wang}, \binits{X.}},
\bauthor{\bsnm{Xie}, \binits{Z.}},
\bauthor{\bsnm{Zhou}, \binits{J.}},
\bauthor{\bsnm{Wang}, \binits{Y.}},
\bauthor{\bsnm{Yang}, \binits{L.}},
\bauthor{\bsnm{Jiang}, \binits{X.}},
\bauthor{\bsnm{Bae}, \binits{J.}},
\bauthor{\bsnm{Son}, \binits{M.H.}},
\bauthor{\bsnm{Ye}, \binits{Q.}}, \betal:
\batitle{Large-scale multi-sequence pretraining for generalizable {MRI} analysis in versatile clinical applications}.
\bjtitle{Nature Biomedical Engineering}
(\byear{2026})
\end{barticle}
\endbibitem

%%% 9
\bibitem[\protect\citeauthoryear{Wang et~al.}{2026}]{wang2026mmkdclip}
\begin{barticle}
\bauthor{\bsnm{Wang}, \binits{S.}},
\bauthor{\bsnm{Jin}, \binits{Z.}},
\bauthor{\bsnm{Hu}, \binits{M.}},
\bauthor{\bsnm{Safari}, \binits{M.}},
\bauthor{\bsnm{Gao}, \binits{Y.}},
\bauthor{\bsnm{Zhao}, \binits{F.}},
\bauthor{\bsnm{Chang}, \binits{C.-W.}},
\bauthor{\bsnm{Qiu}, \binits{R.L.}},
\bauthor{\bsnm{Roper}, \binits{J.}},
\bauthor{\bsnm{Yu}, \binits{D.S.}}, \betal:
\batitle{A generalist biomedical vision-language model via multi-{CLIP} knowledge distillation}.
\bjtitle{Nature Communications}
\bvolume{17}(\bissue{1}),
7352
(\byear{2026})
\end{barticle}
\endbibitem

%%% 10
\bibitem[\protect\citeauthoryear{Blankemeier et~al.}{2026}]{blankemeier2026merlin}
\begin{barticle}
\bauthor{\bsnm{Blankemeier}, \binits{L.}},
\bauthor{\bsnm{Kumar}, \binits{A.}},
\bauthor{\bsnm{Cohen}, \binits{J.P.}},
\bauthor{\bsnm{Liu}, \binits{J.}},
\bauthor{\bsnm{Liu}, \binits{L.}},
\bauthor{\bsnm{Van~Veen}, \binits{D.}},
\bauthor{\bsnm{Gardezi}, \binits{S.J.S.}},
\bauthor{\bsnm{Yu}, \binits{H.}},
\bauthor{\bsnm{Paschali}, \binits{M.}},
\bauthor{\bsnm{Chen}, \binits{Z.}}, \betal:
\batitle{{Merlin}: a computed tomography vision--language foundation model and dataset}.
\bjtitle{Nature}
\bvolume{652}(\bissue{8112}),
1318--1328
(\byear{2026})
\end{barticle}
\endbibitem

%%% 11
\bibitem[\protect\citeauthoryear{Mulliqi et~al.}{2026}]{mulliqi2026comparative}
\begin{barticle}
\bauthor{\bsnm{Mulliqi}, \binits{N.}},
\bauthor{\bsnm{Blilie}, \binits{A.}},
\bauthor{\bsnm{Ji}, \binits{X.}},
\bauthor{\bsnm{Szolnoky}, \binits{K.}},
\bauthor{\bsnm{Olsson}, \binits{H.}},
\bauthor{\bsnm{Boman}, \binits{S.E.}},
\bauthor{\bsnm{Titus}, \binits{M.}},
\bauthor{\bsnm{Gonzalez}, \binits{G.M.}},
\bauthor{\bsnm{Mielcarz}, \binits{J.A.}},
\bauthor{\bsnm{Valkonen}, \binits{M.}}, \betal:
\batitle{Comparative analysis of end-to-end learning and foundation models for clinical-grade prostate pathology}.
\bjtitle{Nature Communications}
\bvolume{17}(\bissue{1}),
11985
(\byear{2026})
\end{barticle}
\endbibitem

%%% 12
\bibitem[\protect\citeauthoryear{Zhang and Metaxas}{2024}]{zhang2024challenges}
\begin{barticle}
\bauthor{\bsnm{Zhang}, \binits{S.}},
\bauthor{\bsnm{Metaxas}, \binits{D.}}:
\batitle{On the challenges and perspectives of foundation models for medical image analysis}.
\bjtitle{Medical Image Analysis}
\bvolume{91},
102996
(\byear{2024})
\end{barticle}
\endbibitem

%%% 13
\bibitem[\protect\citeauthoryear{Kondepudi et~al.}{2026}]{kondepudi2026health}
\begin{barticle}
\bauthor{\bsnm{Kondepudi}, \binits{A.}},
\bauthor{\bsnm{Rao}, \binits{A.}},
\bauthor{\bsnm{Zhao}, \binits{C.}},
\bauthor{\bsnm{Lyu}, \binits{Y.}},
\bauthor{\bsnm{Harake}, \binits{S.}},
\bauthor{\bsnm{Banerjee}, \binits{S.}},
\bauthor{\bsnm{Ogle}, \binits{J.}},
\bauthor{\bsnm{Joshi}, \binits{R.}},
\bauthor{\bsnm{Meissner}, \binits{A.-K.}},
\bauthor{\bsnm{Hou}, \binits{X.}}, \betal:
\batitle{Health system learning enables generalist neuroimaging models}.
\bjtitle{Nature Medicine}
\bvolume{32}(\bissue{8}),
2831--2837
(\byear{2026})
\end{barticle}
\endbibitem

%%% 14
\bibitem[\protect\citeauthoryear{Tao et~al.}{2026}]{tao2026renalclip}
\begin{barticle}
\bauthor{\bsnm{Tao}, \binits{Y.}},
\bauthor{\bsnm{Zhao}, \binits{Z.}},
\bauthor{\bsnm{Wang}, \binits{Z.}},
\bauthor{\bsnm{Luo}, \binits{X.}},
\bauthor{\bsnm{Chen}, \binits{F.}},
\bauthor{\bsnm{Wang}, \binits{K.}},
\bauthor{\bsnm{Wu}, \binits{C.}},
\bauthor{\bsnm{Zhang}, \binits{X.}},
\bauthor{\bsnm{Zhang}, \binits{S.}},
\bauthor{\bsnm{Yao}, \binits{J.}}, \betal:
\batitle{A disease-centric vision-language foundation model for precision oncology in kidney cancer}.
\bjtitle{Nature Communications}
\bvolume{17}(\bissue{1}),
7313
(\byear{2026})
\end{barticle}
\endbibitem

%%% 15
\bibitem[\protect\citeauthoryear{Oquab et~al.}{2024}]{oquab2024dinov2}
\begin{botherref}
\oauthor{\bsnm{Oquab}, \binits{M.}},
\oauthor{\bsnm{Darcet}, \binits{T.}},
\oauthor{\bsnm{Moutakanni}, \binits{T.}},
\oauthor{\bsnm{Vo}, \binits{H.V.}},
\oauthor{\bsnm{Szafraniec}, \binits{M.}},
\oauthor{\bsnm{Khalidov}, \binits{V.}},
\oauthor{\bsnm{Fernandez}, \binits{P.}},
\oauthor{\bsnm{Haziza}, \binits{D.}},
\oauthor{\bsnm{Massa}, \binits{F.}},
\oauthor{\bsnm{El-Nouby}, \binits{A.}}, \betal:
{DINOv2}: Learning robust visual features without supervision.
Transactions on Machine Learning Research
(2024)
\end{botherref}
\endbibitem

%%% 16
\bibitem[\protect\citeauthoryear{Liu et~al.}{2026}]{liu2026personalized}
\begin{barticle}
\bauthor{\bsnm{Liu}, \binits{X.}},
\bauthor{\bsnm{Tang}, \binits{Y.}},
\bauthor{\bsnm{Zhang}, \binits{S.}}, \betal:
\batitle{Personalized neoadjuvant treatment regimen selection in locally advanced rectal cancer based on regimen-specific response modeling}.
\bjtitle{npj Digit. Med.}
\bvolume{9},
636
(\byear{2026})
\end{barticle}
\endbibitem

%%% 17
\bibitem[\protect\citeauthoryear{Vickers and Elkin}{2006}]{vickers2006decision}
\begin{barticle}
\bauthor{\bsnm{Vickers}, \binits{A.J.}},
\bauthor{\bsnm{Elkin}, \binits{E.B.}}:
\batitle{Decision curve analysis: A novel method for evaluating prediction models}.
\bjtitle{Medical Decision Making}
\bvolume{26}(\bissue{6}),
565--574
(\byear{2006})
\end{barticle}
\endbibitem

%%% 18
\bibitem[\protect\citeauthoryear{Vickers et~al.}{2016}]{vickers2016netbenefit}
\begin{barticle}
\bauthor{\bsnm{Vickers}, \binits{A.J.}},
\bauthor{\bsnm{Van~Calster}, \binits{B.}},
\bauthor{\bsnm{Steyerberg}, \binits{E.W.}}:
\batitle{Net benefit approaches to the evaluation of prediction models, molecular markers, and diagnostic tests}.
\bjtitle{BMJ}
\bvolume{352},
i6
(\byear{2016})
\end{barticle}
\endbibitem

%%% 19
\bibitem[\protect\citeauthoryear{van~der Maaten and Hinton}{2008}]{vandermaaten2008tsne}
\begin{barticle}
\bauthor{\bparticle{van~der} \bsnm{Maaten}, \binits{L.}},
\bauthor{\bsnm{Hinton}, \binits{G.}}:
\batitle{Visualizing data using {t-SNE}}.
\bjtitle{Journal of Machine Learning Research}
\bvolume{9}(\bissue{86}),
2579--2605
(\byear{2008})
\end{barticle}
\endbibitem

%%% 20
\bibitem[\protect\citeauthoryear{Tiu et~al.}{2022}]{tiu2022expert}
\begin{barticle}
\bauthor{\bsnm{Tiu}, \binits{E.}},
\bauthor{\bsnm{Talius}, \binits{E.}},
\bauthor{\bsnm{Patel}, \binits{P.}},
\bauthor{\bsnm{Langlotz}, \binits{C.P.}},
\bauthor{\bsnm{Ng}, \binits{A.Y.}},
\bauthor{\bsnm{Rajpurkar}, \binits{P.}}:
\batitle{Expert-level detection of pathologies from unannotated chest x-ray images via self-supervised learning}.
\bjtitle{Nature Biomedical Engineering}
\bvolume{6}(\bissue{12}),
1399--1406
(\byear{2022})
\end{barticle}
\endbibitem

%%% 21
\bibitem[\protect\citeauthoryear{Acosta et~al.}{2022}]{acosta2022multimodal}
\begin{barticle}
\bauthor{\bsnm{Acosta}, \binits{J.N.}},
\bauthor{\bsnm{Falcone}, \binits{G.J.}},
\bauthor{\bsnm{Rajpurkar}, \binits{P.}},
\bauthor{\bsnm{Topol}, \binits{E.J.}}:
\batitle{Multimodal biomedical {AI}}.
\bjtitle{Nature Medicine}
\bvolume{28}(\bissue{9}),
1773--1784
(\byear{2022})
\end{barticle}
\endbibitem

%%% 22
\bibitem[\protect\citeauthoryear{Moor et~al.}{2023}]{moor2023foundation}
\begin{barticle}
\bauthor{\bsnm{Moor}, \binits{M.}},
\bauthor{\bsnm{Banerjee}, \binits{O.}},
\bauthor{\bsnm{Abad}, \binits{Z.S.H.}},
\bauthor{\bsnm{Krumholz}, \binits{H.M.}},
\bauthor{\bsnm{Leskovec}, \binits{J.}},
\bauthor{\bsnm{Topol}, \binits{E.J.}},
\bauthor{\bsnm{Rajpurkar}, \binits{P.}}:
\batitle{Foundation models for generalist medical artificial intelligence}.
\bjtitle{Nature}
\bvolume{616}(\bissue{7956}),
259--265
(\byear{2023})
\end{barticle}
\endbibitem

%%% 23
\bibitem[\protect\citeauthoryear{Smith et~al.}{2008}]{smith2008prognostic}
\begin{barticle}
\bauthor{\bsnm{Smith}, \binits{N.J.}},
\bauthor{\bsnm{Barbachano}, \binits{Y.}},
\bauthor{\bsnm{Norman}, \binits{A.R.}},
\bauthor{\bsnm{Swift}, \binits{R.I.}},
\bauthor{\bsnm{Abulafi}, \binits{A.M.}},
\bauthor{\bsnm{Brown}, \binits{G.}}:
\batitle{Prognostic significance of magnetic resonance imaging-detected extramural vascular invasion in rectal cancer}.
\bjtitle{Journal of British Surgery}
\bvolume{95}(\bissue{2}),
229--236
(\byear{2008})
\end{barticle}
\endbibitem

%%% 24
\bibitem[\protect\citeauthoryear{Kumar et~al.}{2022}]{kumar2022finetuning}
\begin{bchapter}
\bauthor{\bsnm{Kumar}, \binits{A.}},
\bauthor{\bsnm{Raghunathan}, \binits{A.}},
\bauthor{\bsnm{Jones}, \binits{R.}},
\bauthor{\bsnm{Ma}, \binits{T.}},
\bauthor{\bsnm{Liang}, \binits{P.}}:
\bctitle{Fine-tuning can distort pretrained features and underperform out-of-distribution}.
In: \bbtitle{International Conference on Learning Representations}
(\byear{2022})
\end{bchapter}
\endbibitem

%%% 25
\bibitem[\protect\citeauthoryear{Geirhos et~al.}{2020}]{geirhos2020shortcut}
\begin{barticle}
\bauthor{\bsnm{Geirhos}, \binits{R.}},
\bauthor{\bsnm{Jacobsen}, \binits{J.-H.}},
\bauthor{\bsnm{Michaelis}, \binits{C.}},
\bauthor{\bsnm{Zemel}, \binits{R.}},
\bauthor{\bsnm{Brendel}, \binits{W.}},
\bauthor{\bsnm{Bethge}, \binits{M.}},
\bauthor{\bsnm{Wichmann}, \binits{F.A.}}:
\batitle{Shortcut learning in deep neural networks}.
\bjtitle{Nature Machine Intelligence}
\bvolume{2}(\bissue{11}),
665--673
(\byear{2020})
\end{barticle}
\endbibitem

%%% 26
\bibitem[\protect\citeauthoryear{Castro et~al.}{2020}]{castro2020causality}
\begin{barticle}
\bauthor{\bsnm{Castro}, \binits{D.C.}},
\bauthor{\bsnm{Walker}, \binits{I.}},
\bauthor{\bsnm{Glocker}, \binits{B.}}:
\batitle{Causality matters in medical imaging}.
\bjtitle{Nature Communications}
\bvolume{11}(\bissue{1}),
3673
(\byear{2020})
\end{barticle}
\endbibitem

%%% 27
\bibitem[\protect\citeauthoryear{Radford et~al.}{2021}]{radford2021clip}
\begin{bchapter}
\bauthor{\bsnm{Radford}, \binits{A.}},
\bauthor{\bsnm{Kim}, \binits{J.W.}},
\bauthor{\bsnm{Hallacy}, \binits{C.}},
\bauthor{\bsnm{Ramesh}, \binits{A.}},
\bauthor{\bsnm{Goh}, \binits{G.}},
\bauthor{\bsnm{Agarwal}, \binits{S.}},
\bauthor{\bsnm{Sastry}, \binits{G.}},
\bauthor{\bsnm{Askell}, \binits{A.}},
\bauthor{\bsnm{Mishkin}, \binits{P.}},
\bauthor{\bsnm{Clark}, \binits{J.}}, \betal:
\bctitle{Learning transferable visual models from natural language supervision}.
In: \bbtitle{International Conference on Machine Learning},
pp. 8748--8763
(\byear{2021}).
\bpublisher{PMLR}
\end{bchapter}
\endbibitem

%%% 28
\bibitem[\protect\citeauthoryear{Glynne-Jones et~al.}{2017}]{glynnejones2017rectal}
\begin{barticle}
\bauthor{\bsnm{Glynne-Jones}, \binits{R.}},
\bauthor{\bsnm{Wyrwicz}, \binits{L.}},
\bauthor{\bsnm{Tiret}, \binits{E.}},
\bauthor{\bsnm{Brown}, \binits{G.}},
\bauthor{\bsnm{R{\"{o}}del}, \binits{C.}},
\bauthor{\bsnm{Cervantes}, \binits{A.}},
\bauthor{\bsnm{Arnold}, \binits{D.}}:
\batitle{Rectal cancer: {ESMO} clinical practice guidelines for diagnosis, treatment and follow-up}.
\bjtitle{Annals of Oncology}
\bvolume{28}(\bissue{Suppl. 4}),
iv22--iv40
(\byear{2017})
\end{barticle}
\endbibitem

%%% 29
\bibitem[\protect\citeauthoryear{Verheij et~al.}{2024}]{verheij2024opra}
\begin{barticle}
\bauthor{\bsnm{Verheij}, \binits{F.S.}},
\bauthor{\bsnm{Omer}, \binits{D.M.}},
\bauthor{\bsnm{Williams}, \binits{H.}},
\bauthor{\bsnm{Lin}, \binits{S.T.}},
\bauthor{\bsnm{Qin}, \binits{L.-X.}},
\bauthor{\bsnm{Buckley}, \binits{J.T.}},
\bauthor{\bsnm{Thompson}, \binits{H.M.}},
\bauthor{\bsnm{Yuval}, \binits{J.B.}},
\bauthor{\bsnm{Kim}, \binits{J.K.}},
\bauthor{\bsnm{Dunne}, \binits{R.F.}}, \betal:
\batitle{Long-term results of organ preservation in patients with rectal adenocarcinoma treated with total neoadjuvant therapy: The randomized phase ii {OPRA} trial}.
\bjtitle{Journal of Clinical Oncology}
\bvolume{42}(\bissue{5}),
500--506
(\byear{2024})
\end{barticle}
\endbibitem

%%% 30
\bibitem[\protect\citeauthoryear{Rajpurkar et~al.}{2022}]{rajpurkar2022ai}
\begin{barticle}
\bauthor{\bsnm{Rajpurkar}, \binits{P.}},
\bauthor{\bsnm{Chen}, \binits{E.}},
\bauthor{\bsnm{Banerjee}, \binits{O.}},
\bauthor{\bsnm{Topol}, \binits{E.J.}}:
\batitle{{AI} in health and medicine}.
\bjtitle{Nature Medicine}
\bvolume{28}(\bissue{1}),
31--38
(\byear{2022})
\end{barticle}
\endbibitem

%%% 31
\bibitem[\protect\citeauthoryear{Boehm et~al.}{2022}]{boehm2022harnessing}
\begin{barticle}
\bauthor{\bsnm{Boehm}, \binits{K.M.}},
\bauthor{\bsnm{Khosravi}, \binits{P.}},
\bauthor{\bsnm{Vanguri}, \binits{R.}},
\bauthor{\bsnm{Gao}, \binits{J.}},
\bauthor{\bsnm{Shah}, \binits{S.P.}}:
\batitle{Harnessing multimodal data integration to advance precision oncology}.
\bjtitle{Nature Reviews Cancer}
\bvolume{22}(\bissue{2}),
114--126
(\byear{2022})
\end{barticle}
\endbibitem

%%% 32
\bibitem[\protect\citeauthoryear{Gu et~al.}{2022}]{gu2022biomedbert}
\begin{barticle}
\bauthor{\bsnm{Gu}, \binits{Y.}},
\bauthor{\bsnm{Tinn}, \binits{R.}},
\bauthor{\bsnm{Cheng}, \binits{H.}},
\bauthor{\bsnm{Lucas}, \binits{M.}},
\bauthor{\bsnm{Usuyama}, \binits{N.}},
\bauthor{\bsnm{Liu}, \binits{X.}},
\bauthor{\bsnm{Naumann}, \binits{T.}},
\bauthor{\bsnm{Gao}, \binits{J.}},
\bauthor{\bsnm{Poon}, \binits{H.}}:
\batitle{Domain-specific language model pretraining for biomedical natural language processing}.
\bjtitle{ACM Transactions on Computing for Healthcare}
\bvolume{3}(\bissue{1}),
1--23
(\byear{2022})
\end{barticle}
\endbibitem

%%% 33
\bibitem[\protect\citeauthoryear{Hu et~al.}{2022}]{hu2022lora}
\begin{bchapter}
\bauthor{\bsnm{Hu}, \binits{E.J.}},
\bauthor{\bsnm{Shen}, \binits{Y.}},
\bauthor{\bsnm{Wallis}, \binits{P.}},
\bauthor{\bsnm{Allen-Zhu}, \binits{Z.}},
\bauthor{\bsnm{Li}, \binits{Y.}},
\bauthor{\bsnm{Wang}, \binits{S.}},
\bauthor{\bsnm{Wang}, \binits{L.}},
\bauthor{\bsnm{Chen}, \binits{W.}}:
\bctitle{Lo{RA}: Low-rank adaptation of large language models}.
In: \bbtitle{International Conference on Learning Representations}
(\byear{2022})
\end{bchapter}
\endbibitem

%%% 34
\bibitem[\protect\citeauthoryear{Caron et~al.}{2021}]{caron2021dino}
\begin{bchapter}
\bauthor{\bsnm{Caron}, \binits{M.}},
\bauthor{\bsnm{Touvron}, \binits{H.}},
\bauthor{\bsnm{Misra}, \binits{I.}},
\bauthor{\bsnm{J\'egou}, \binits{H.}},
\bauthor{\bsnm{Mairal}, \binits{J.}},
\bauthor{\bsnm{Bojanowski}, \binits{P.}},
\bauthor{\bsnm{Joulin}, \binits{A.}}:
\bctitle{Emerging properties in self-supervised vision transformers}.
In: \bbtitle{Proceedings of the IEEE/CVF International Conference on Computer Vision (ICCV)},
pp. 9650--9660
(\byear{2021})
\end{bchapter}
\endbibitem

%%% 35
\bibitem[\protect\citeauthoryear{Zhou et~al.}{2022}]{zhou2022ibot}
\begin{bchapter}
\bauthor{\bsnm{Zhou}, \binits{J.}},
\bauthor{\bsnm{Wei}, \binits{C.}},
\bauthor{\bsnm{Wang}, \binits{H.}},
\bauthor{\bsnm{Shen}, \binits{W.}},
\bauthor{\bsnm{Xie}, \binits{C.}},
\bauthor{\bsnm{Yuille}, \binits{A.}},
\bauthor{\bsnm{Kong}, \binits{T.}}:
\bctitle{{iBOT}: Image {BERT} pre-training with online tokenizer}.
In: \bbtitle{International Conference on Learning Representations}
(\byear{2022})
\end{bchapter}
\endbibitem

\end{thebibliography}

\end{document}